\documentclass[10pt]{article}
\PassOptionsToPackage{dvipsnames,svgnames,x11names}{xcolor}
\usepackage[citestyle=numbers]{colab}

\usepackage{placeins}
\usepackage{bookmark}

\newcommand{\NA}{\textnormal{N/A}}

\newcommand{\widepapertablestyle}{%
  \fontsize{8.5}{9.8}\selectfont
  \renewcommand{\arraystretch}{1.00}%
  \setlength{\tabcolsep}{2.2pt}%
  \setlength{\aboverulesep}{1.2pt}%
  \setlength{\belowrulesep}{1.2pt}%
}

\newcommand{\papertablestyle}{%
  \fontsize{8.5}{10.0}\selectfont
  \renewcommand{\arraystretch}{1.05}%
  \setlength{\tabcolsep}{4pt}%
  \setlength{\aboverulesep}{1.6pt}%
  \setlength{\belowrulesep}{1.6pt}%
}

\AtBeginDocument{%
  \setlength{\abovedisplayskip}{7pt plus 2pt minus 2pt}%
  \setlength{\belowdisplayskip}{7pt plus 2pt minus 2pt}%
  \setlength{\abovedisplayshortskip}{4pt plus 2pt minus 2pt}%
  \setlength{\belowdisplayshortskip}{5pt plus 2pt minus 2pt}%
}

\newcommand{\captitle}[1]{{\sffamily\bfseries\color{colabDarkText}#1}}
\newcommand{\narrowcap}{\captionsetup{width=0.82\textwidth}}
\newcommand{\medcap}{\captionsetup{width=0.92\textwidth}}
\newcommand{\leadpara}[1]{\par\noindent\textbf{#1}}

\title{WeaveMem: Scalable Streaming Memory with Interval Dynamics}

\author{%
  \href{https://openreview.net/profile?id=~Duo_Xu7}{\textcolor{colabDarkText}{Duo Xu}}$^{1,2,*}$ \quad
  \href{https://openreview.net/profile?id=~Ziyu_Wei2}{\textcolor{colabDarkText}{Ziyu Wei}}$^{1,*}$ \quad
  \href{https://openreview.net/profile?id=~Ziqin_Wang2}{\textcolor{colabDarkText}{Ziqin Wang}}$^{1,2,\dagger}$ \quad
  \href{https://openreview.net/profile?id=~Jie_Hu4}{\textcolor{colabDarkText}{Jie Hu}}$^{2}$ \quad
  \href{https://openreview.net/profile?id=~Jiahao_Xie2}{\textcolor{colabDarkText}{Jiahao Xie}}$^{1,\dagger}$ \quad
  \href{https://openreview.net/profile?id=~Si_Liu5}{\textcolor{colabDarkText}{Si Liu}}$^{1}$ \\[4pt]
  {\normalsize $^{1}$Colab, Beihang University \quad $^{2}$Meituan \qquad {\small\color{colabGray}$^{*}$Equal contribution \quad $^{\dagger}$Corresponding authors}}
}

\hypersetup{pdfauthor={Duo Xu, Ziyu Wei, Ziqin Wang, Jie Hu, Jiahao Xie, Si Liu}}

\labname{Colab}
\institution{}
\colabdate{December 2026}
\paperurl{}
\githuburl{https://github.com/Wyatt2021/WeaveMem}
\huggingfaceurl{}
\dataurl{}

\colabrunningtitle{WeaveMem: Scalable Streaming Memory with Interval Dynamics}

\makeatletter
\newcommand{\maybeRenderColabLinks}{%
  \def\@anyurl{0}%
  \ifx\@paperurl\empty\else\def\@anyurl{1}\fi
  \ifx\@githuburl\empty\else\def\@anyurl{1}\fi
  \ifx\@huggingfaceurl\empty\else\def\@anyurl{1}\fi
  \ifx\@dataurl\empty\else\def\@anyurl{1}\fi
  \ifnum\@anyurl=1
    \par\vspace{0.22cm}\noindent{\small\color{colabGray}%
    \def\@needsep{0}%
    \ifx\@paperurl\empty\else\linkicon\hspace{0.45em}\url{\@paperurl}\def\@needsep{1}\fi
    \ifx\@githuburl\empty\else\ifnum\@needsep=1\hspace{1.6em}\fi\githubicon\hspace{0.45em}\url{\@githuburl}\def\@needsep{1}\fi
    \ifx\@huggingfaceurl\empty\else\ifnum\@needsep=1\hspace{1.6em}\fi\hficon\hspace{0.45em}\url{\@huggingfaceurl}\def\@needsep{1}\fi
    \ifx\@dataurl\empty\else\ifnum\@needsep=1\hspace{1.6em}\fi\dbicon\hspace{0.45em}\url{\@dataurl}\fi
    \par}%
  \fi
}
\makeatother

\begin{document}

\maketitle
\vspace{-0.32cm}

\begin{colababstract}
Memory is essential for long-horizon manipulation, where past observations help vision-language-action (VLA) models distinguish visually similar situations that require different actions. Existing designs face a trade-off between preserving temporal detail and keeping visual history efficient to access. Sparse keyframes can miss intervening events, while dense video histories accumulate redundant frames and become costly to process.
We introduce \textbf{WeaveMem}, a streaming visual memory that organizes demonstration and execution histories into blocks, pairing visual anchors with compact tokens for subsequent changes. Given an anchor frame and its interval frames, \textbf{DynEx} produces these tokens and is trained with latent video reconstruction and motion supervision. New observations extend the active block until the next anchor, allowing WeaveMem to reuse cached features and key--value states along stable prefixes. The training-free \textbf{DynSelect} uses current views, instruction, and robot state to select blocks for action prediction while retaining the full history for later decisions.
On RoboMME and MIKASA-Robo-VLA-30, WeaveMem achieves 61.17\% and 30.67\% success, respectively, and transfers to a physical Dual YAM bimanual robot. In a RoboMME ablation, adding interval dynamics improves mean success by 15.88 percentage points over keyframes alone, with gains in all four task categories. Jointly scaling training data and updates raises RoboMME success to 85.00\%, while current-only and keyframe baselines plateau earlier. At inference, WeaveMem also improves readout efficiency: history KV reuse and selection of nine history blocks yield a $1.68\times$ speedup over full-history recomputation, with a 4.75-percentage-point drop in success.
\maybeRenderColabLinks
\end{colababstract}

\vspace{0.10cm}
\noindent\begin{minipage}{\textwidth}
  \centering
  \captionsetup{hypcap=false,skip=4pt}
  \includegraphics[width=0.95\textwidth]{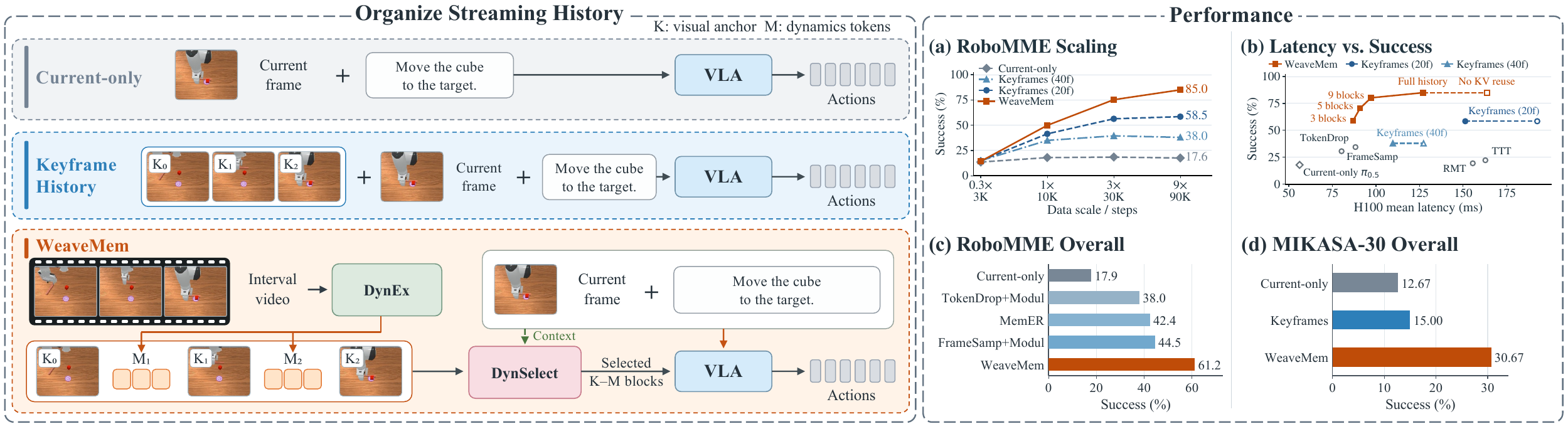}
  \captionof{figure}{\captitle{Overview of WeaveMem.} WeaveMem augments visual anchors with compact interval dynamics and selects relevant history blocks for action. The left panel compares this organization with current-only and keyframe-history policies. Panels (a)--(d) show joint data--compute scaling, latency versus success, and overall success on RoboMME and MIKASA-30.}
  \label{fig:motivation}
\end{minipage}\par
\vspace{0.05cm}

\section{Introduction}

Vision-language-action models bring visual and language understanding to robot control, advancing general-purpose manipulation and generalization across tasks~\cite{openvla,pi0,pi05,starvla,robointer,rt2,openvlaoft,spatialvla}. Real-world manipulation, however, often consists of sequential, interdependent interactions. In tasks such as tracking occluded objects, counting repeated operations, and reproducing demonstrations, the same current observation and instruction can require different actions depending on prior events~\cite{robomme,mikasarobo,rmbench,liberomem,sam2act}, an ambiguity that conventional VLAs conditioned only on current inputs cannot resolve. Historical memory is therefore essential for inferring task state and making reliable decisions.

Recent work has made progress in equipping VLAs with memory. RoboFlamingo~\cite{roboflamingo}, HAMLET~\cite{hamlet}, Embodied-SlotSSM~\cite{liberomem}, and RoboTTT~\cite{robottt} summarize past observations through recurrent hidden states, learned memory tokens, state-space updates, or fast weights. These representations compactly maintain task context, but the compressed state limits direct access to earlier visual details. MEM~\cite{mem}, HiMe~\cite{hime}, and MemER~\cite{memer} instead organize experience in language as event descriptions, task progress, or subtask instructions. Language gives memory semantic structure, yet abstraction may discard fine-grained spatial relations and motion. RoboMME~\cite{robomme}, EventVLA~\cite{eventvla}, NativeMEM~\cite{nativemem}, and MemoryVLA~\cite{memoryvla} retain keyframes or their visual features through uniform sampling, event selection, or retrieval, providing visual evidence that the policy can revisit. These memories preserve more direct scene information, but storing snapshots does not necessarily preserve what happened between them. Denser sampling also introduces repeated appearance information and increases the cost of updating and reading history. This trade-off raises a central question for visual memory: \textit{How can we preserve scene states and the changes between them in a compact memory that supports efficient updates and selective access as history grows?}

We propose \textbf{WeaveMem}, a streaming visual memory that stores, updates, and reads history in anchor--dynamics blocks (Fig.~\ref{fig:motivation}, left). Each block pairs a visual anchor with compact tokens that describe changes in the following interval.
Given an anchor frame and the observed frames in its interval, \textbf{DynEx} produces these tokens using a frozen video VAE and a learned anchor-conditioned compressor. We train the compressor with latent reconstruction and temporal-difference losses, together with flow and mask supervision. Demonstration and execution histories use the same block structure, and a shared temporal encoding places both token types on a common timeline within each stage. New observations extend the active block, and WeaveMem reuses cached features and KV states along the stable causal prefix.
At each decision, \textbf{DynSelect} uses the current views, instruction, and robot state to score the history blocks. It aggregates context-to-history attention from early model layers and passes the highest-scoring blocks to the action module in chronological order. This training-free method keeps each selected anchor paired with its interval dynamics and retains the full KV cache for subsequent decisions.

We evaluate WeaveMem on RoboMME and MIKASA-Robo-VLA-30, a randomly sampled subset of MIKASA-Robo-VLA with ten tasks from each of the short-, medium-, and long-horizon groups. WeaveMem achieves 61.17\% mean success on RoboMME, 16.66 percentage points higher than the reported FrameSamp+Modul baseline (Fig.~\ref{fig:motivation}(c)), and 30.67\% on MIKASA-Robo-VLA-30 (Fig.~\ref{fig:motivation}(d)). In a RoboMME ablation, adding interval dynamics to keyframe history improves mean success by 15.88 percentage points, with gains in all four task categories. In a separate study, we increase the number of training trajectories and optimization steps proportionally. At the largest budget, WeaveMem reaches 85.00\% success on RoboMME, widening its lead even over the more densely sampled keyframe policy (Fig.~\ref{fig:motivation}(a)). At inference, reusing history KV and reading a small set of relevant blocks reduces latency while retaining most of the success achieved with full history (Fig.~\ref{fig:motivation}(b)). Blocks skipped at one decision remain available when the task calls for earlier evidence. Real-robot experiments on a bimanual Dual YAM robot further validate transfer to physical manipulation.

\section{Related Work}

\subsection{Vision-Language-Action Models}
Vision-language-action (VLA) models adapt pretrained visual and linguistic representations to robot control, grounding task instructions in the robot's observations. RT-2~\cite{rt2} and OpenVLA~\cite{openvla} predict discrete action tokens, while $\pi_0$~\cite{pi0} and DexVLA~\cite{dexvla} generate continuous actions through flow matching and diffusion, respectively. HybridVLA~\cite{hybridvla} combines discrete and continuous action modeling. SpatialVLA~\cite{spatialvla} explicitly models spatial structure, and training on heterogeneous robot data has broadened the range of tasks and embodiments a single policy can handle across diverse manipulation settings~\cite{pi05,xvla,lingbotvla,grootn1,internvlaa1}.

\subsection{Memory for VLA Models}
VLA memory systems differ in what they retain from earlier observations. Recurrent states, learned memory tokens, and object-centric representations provide compact summaries~\cite{roboflamingo,hamlet,slotvla,liberomem}. Other methods combine visual and linguistic context or retrieve keyframes to generate subtask instructions~\cite{mem,hime,memer}. RoboMME's FrameSamp variant~\cite{robomme} samples frames uniformly, while other visual memory methods use event selection, frame compression, or feature retrieval~\cite{eventvla,nativemem,memoryvla,gmp}. Motion features and visual traces capture changes across observations~\cite{fourdvla,swiftvla,tracevla,hifvla}, and latent actions learned from video transitions can supervise policy training~\cite{lapa,univla}. MotionVLA~\cite{motionvla} encodes a short video window into trajectory tokens queried by the current view. WeaveMem pairs each visual anchor with the dynamics of the following interval, allowing the policy to retrieve scene states and subsequent changes together.

\subsection{Efficient Inference with Visual History}
VLA inference involves both visual processing and action generation. OpenVLA-OFT~\cite{openvlaoft} decodes action chunks in parallel. EfficientVLA~\cite{efficientvla} combines visual-token pruning with diffusion-feature reuse, and CogVLA~\cite{cogvla} uses instruction-driven routing and sparsification. Policies with visual history often share much of their input across decisions. SimpleMemVLA~\cite{simplememvla} precomputes shared video prefixes during action execution. Caching saves repeated computation, and readout cost can still grow with history length. WeaveMem reuses cached features and key--value states along stable prefixes, and DynSelect limits how many blocks the action module reads while retaining the full cache for subsequent decisions throughout execution.

\section{WeaveMem}
\label{sec:method}

\begin{figure}[t]
  \centering
  \includegraphics[width=0.85\textwidth]{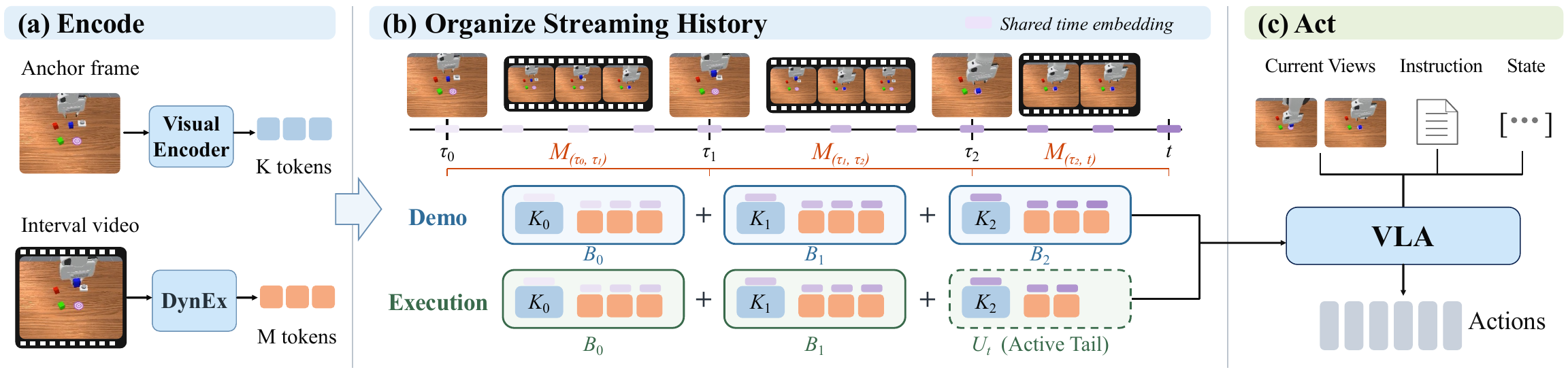}
  \caption{\captitle{WeaveMem: streaming state--change memory.} Visual anchors retain scene states; dynamics tokens encode interval changes. Shared temporal embeddings place both token types on a common timeline. Demonstration and execution histories form interleaved blocks, with new observations extending the tail. The VLA predicts actions from this memory, current views, instruction, and robot state.}
  \label{fig:method}
\end{figure}

\subsection{Preliminaries}
\label{sec:preliminaries}
At decision step $t$, a vision-language-action policy receives a language instruction $\ell$, current visual observations $o_t$, and the robot state $s_t$. In memory-dependent manipulation, the next action can also depend on events observed earlier in a demonstration or during execution. We represent this visual history by $H_t$, which contains the fixed demonstration history, when available, followed by the execution history accumulated up to step $t$. The memory-augmented policy predicts an action chunk $A_t$ as
\begin{equation}
    A_t = \pi_\theta(\ell, o_t, s_t, H_t).
\end{equation}

\subsection{Streaming Memory Organization}
\label{sec:layout}

As shown in~\Cref{fig:method}(b), WeaveMem models visual history as a sequence of anchor--dynamics blocks. A visual anchor $K_{\tau_i}$ records the scene at time $\tau_i$, and the DynEx tokens in the same block describe the changes that follow. We write $M_{(a,b]}$ for the dynamics tokens whose target times fall within $(a,b]$.
Demonstration and execution histories use the same layout. For each stage $s\in\{\mathrm{demo},\mathrm{exec}\}$, let $\tau_0<\cdots<\tau_N$ denote its anchor times and $t_s$ the latest observation time. The demonstration ends at a fixed $t_{\mathrm{demo}}$, while $t_{\mathrm{exec}}=t$ advances during execution. Each stage contains $N$ completed blocks and a tail:
\begin{equation}
    B_i = \bigl[K_{\tau_i};\,M_{(\tau_i,\tau_{i+1}]}\bigr], \qquad
    U_{t_s} = \bigl[K_{\tau_N};\,M_{(\tau_N,t_s]}\bigr], \qquad
    H_{t_s}^{(s)} = \bigl[B_0;\cdots;B_{N-1};\,U_{t_s}\bigr].
    \label{eq:history}
\end{equation}
{\looseness=-1 The semicolon denotes token concatenation. The policy history $H_t$ consists of the demonstration history, when provided, followed by the execution history (Fig.~\ref{fig:method}(c)). Visual anchors and dynamics tokens can be sampled at different rates. We encode their observation times on a common timeline within each stage; for token $u$ of type $c$ with feature $x_u$:\par}
\begin{equation}
    h_u = P_c(x_u) + T\!\left(\gamma(\Delta t_u)\right),
    \qquad c\in\{\mathrm{vis},\mathrm{dyn}\},
    \label{eq:time}
\end{equation}
where $P_c$ is a type-specific feature projector, $\gamma$ is a Fourier feature map, and $T$ is shared across both token types. We measure $\Delta t_u$ from the start of the corresponding stage.

During execution, each new observation extends the tail until the next anchor closes the current block and starts a new one. WeaveMem caches the visual and dynamics features of completed blocks and reuses KV states along the unchanged causal prefix across successive decisions.

\begin{figure}[t]
  \centering
  \includegraphics[width=0.80\textwidth]{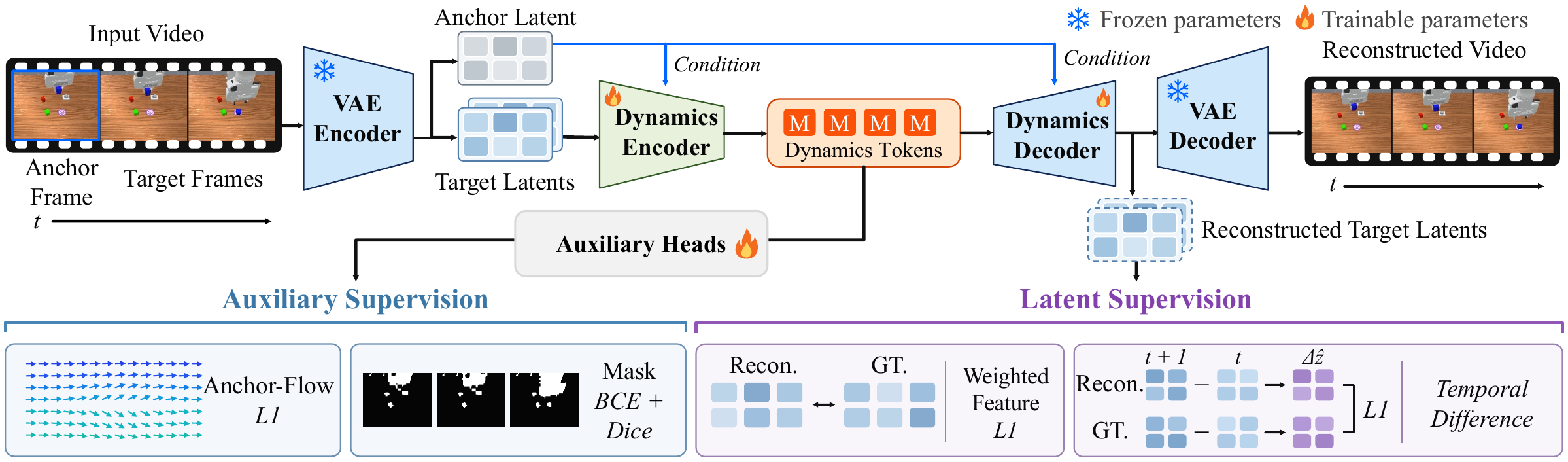}
  \caption{\captitle{DynEx Module.} A frozen VAE encodes anchor and target frames. Conditioned on the anchor latent, the Dynamics Encoder compresses the interval into dynamics tokens, and the Dynamics Decoder reconstructs target latents under reconstruction, temporal-difference, flow, and mask supervision.}
  \label{fig:compression}
\end{figure}

\subsection{DynEx}
\label{sec:compression}

DynEx produces the dynamics tokens stored in the history blocks of Sec.~\ref{sec:layout}. Given an anchor frame and the observed target frames in a video window, a frozen SVD VAE~\cite{svd} encodes them into anchor and target latents $z_a$ and $z_u$ (Fig.~\ref{fig:compression}). The anchor-conditioned \emph{Dynamics Encoder} compresses these latents and their relative differences into dynamics tokens $m_{a,u}$. We assign each token to a history block by its target timestamp, allowing compression windows and history blocks to have different boundaries.

During pretraining, the \emph{Dynamics Decoder} uses the anchor latent $z_a$ and the compressed tokens $m_{a,u}$ to predict a residual for the target latent. The reconstructed latent is
\begin{equation}
    \widehat z_u = z_a + D_\omega(z_a,m_{a,u}).
    \label{eq:decode}
\end{equation}
We train DynEx with the objective
\begin{equation}
    \mathcal L_{\mathrm{comp}} =
    \mathcal L_{\mathrm{rec}}
    + \lambda_{\mathrm{temp}}\mathcal L_{\mathrm{temp}}
    + \lambda_{\mathrm{flow}}\mathcal L_{\mathrm{flow}}
    + \lambda_{\mathrm{mask}}\mathcal L_{\mathrm{mask}}.
    \label{eq:loss}
\end{equation}
The reconstruction loss $\mathcal L_{\mathrm{rec}}$ weights latent $L_1$ errors by motion magnitude. The temporal loss $\mathcal L_{\mathrm{temp}}$ matches consecutive differences in the reconstructed and target latents. The flow and mask losses supervise predictions of anchor-relative flow and dynamic masks, respectively. We use the VAE decoder to visualize reconstructed frames in RGB.

For policy training and inference, we use the frozen VAE and Dynamics Encoder to produce dynamics tokens. The policy reads these tokens alongside their visual anchors as complementary evidence for action prediction.

\subsection{DynSelect}
\label{sec:selector}

\noindent\begin{minipage}[t]{0.52\textwidth}
\vspace{0pt}%
DynSelect is a training-free selector that uses the current instruction, visual observations, and robot state to limit how much history the action module reads (Fig.~\ref{fig:inference}). It scores all candidate history blocks and applies the readout budget when passing blocks to the action module.

\smallskip
In the first four layers, we score the cached history using three query groups: native queries from current images, auxiliary instruction queries, and auxiliary state queries. The auxiliary queries access the history only for scoring, leaving the native token states and persistent KV cache intact. For each layer $r$ and query group $g$, we apply a masked softmax over eligible history keys per attention head and query, sum probabilities over all heads and valid queries, and renormalize over those keys to obtain $\bar a_j^{(r,g)}$ for history token $j$.
\end{minipage}\hfill
\begin{minipage}[t]{0.45\textwidth}
\vspace{0pt}%
\centering
\captionsetup{hypcap=false,skip=3pt}
\includegraphics[width=\linewidth]{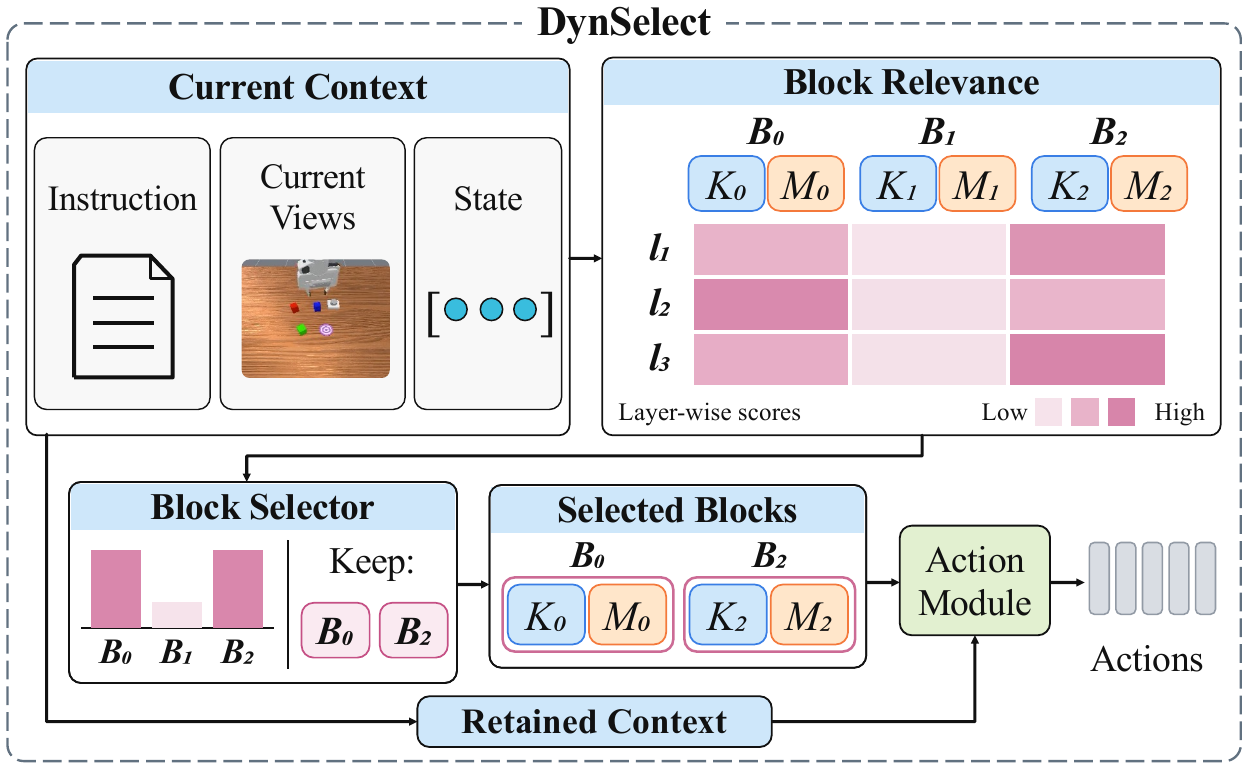}
\captionof{figure}{\captitle{DynSelect.} Context-guided attention scores select complete anchor--dynamics blocks for efficient action readout while retaining the full history cache for later queries.}
\label{fig:inference}
\end{minipage}\par\smallskip

Let $\mathcal L$ denote the scoring layers, $\mathcal G$ the query groups with nonnegative weights $w_g$ summing to one, and $S_i$ the eligible history tokens in block $i$. We aggregate relevance across layers and query groups to compute the block score:

\begin{equation}
    s_i = \frac{1}{|\mathcal L|\,|S_i|}
    \sum_{r\in\mathcal L}
    \sum_{g\in\mathcal G}
    \sum_{j\in S_i}
    w_g\,\bar a_j^{(r,g)}.
    \label{eq:blockscore}
\end{equation}
Averaging over $|S_i|$ controls for differences in block length, while $w_g$ weights visual queries more heavily than auxiliary instruction and state queries (Appendix~\ref{sec:supp_selector}).

Given a readout budget $k$, DynSelect selects up to $k$ highest-scoring blocks and orders them chronologically. The action module directly attends to these blocks alongside the current context. Because the selected KV states were computed with their full causal prefixes, they can also carry information from earlier blocks. DynSelect keeps each selected anchor paired with its interval dynamics and retains the full KV cache for subsequent decisions.

\section{Experiments}
\label{sec:experiments}

We evaluate whether WeaveMem improves memory-dependent action, benefits from additional training experience, and accesses growing history efficiently. Ablations and qualitative examples examine how interval dynamics and structured history contribute to these gains.

\subsection{Experimental Setup}
\label{sec:exp_setup}
We evaluate on RoboMME~\cite{robomme} and MIKASA-Robo-VLA~\cite{mikasavla,mikasaprotocol}. RoboMME contains 16 tasks covering Counting, Permanence, Reference, and Imitation; we use 50 episodes per task, totaling 800. MIKASA-Robo-VLA covers short-, medium-, and long-horizon tasks. Each horizon contains ten tasks evaluated on 20 shared-seed episodes, yielding 600 episodes in total. We report mean task success, with equal weight per task. Category and horizon breakdowns assess how gains vary with memory requirements and task duration.

{\looseness=-1 We build on $\pi_{0.5}$, training the main simulation policies for 40K updates and evaluating ablations at 20K unless otherwise noted. The main RoboMME score averages three inference seeds of the same trained checkpoint. RoboMME baselines are taken from the benchmark's published results~\cite{robomme,diffusionpolicy,openvlaoft,pi05,memoryvla,sam2act,memer}, with oracle-subgoal methods listed separately. We further evaluate real-robot transfer on Dual YAM (Sec.~\ref{sec:exp_real_robot}), with detailed training protocols in Appendix~\ref{sec:supp_implementation}.\par}

\begin{table}[!htbp]
  \centering
  \caption{\captitle{RoboMME success across 16 tasks.} We compare WeaveMem with memory-free policies, memory-based methods, and oracle-subgoal references. All baseline results are reported by RoboMME~\cite{robomme} under their respective training settings. Ours averages three inference seeds. Bold indicates the best non-oracle score, including ties at the displayed precision.}
  \label{tab:robomme}
  \begingroup
\widepapertablestyle
\setlength{\tabcolsep}{1.2pt}
\begin{tabularx}{\textwidth}{@{}l*{4}{>{\centering\arraybackslash}X}*{4}{>{\centering\arraybackslash}X}*{4}{>{\centering\arraybackslash}X}*{4}{>{\centering\arraybackslash}X}>{\centering\arraybackslash}p{26pt}@{}}
\toprule
\multirow{2}{*}{\textbf{Method}} & \multicolumn{4}{c}{\textbf{Counting}} & \multicolumn{4}{c}{\textbf{Permanence}} & \multicolumn{4}{c}{\textbf{Reference}} & \multicolumn{4}{c}{\textbf{Imitation}} & \multirow{2}{*}{\textbf{Avg.}}\\
\cmidrule(lr){2-5}\cmidrule(lr){6-9}\cmidrule(lr){10-13}\cmidrule(lr){14-17}
& BF & PX & SX & SC & VU & BU & VUS & BUS & PH & VR & VPB & VPO & MC & IP & PL & RS &\\
\midrule
\multicolumn{18}{l}{\textit{Oracle subgoals (privileged reference)}}\\
\midrule
SimpleSG+Oracle & 85.8 & 99.8 & 100.0 & 44.7 & 33.1 & 22.0 & 15.6 & 15.6 & 44.0 & 27.8 & 31.3 & 26.0 & 87.3 & 10.0 & 95.3 & 55.1 & 49.58\\
GroundSG+Oracle & 85.8 & 100.0 & 100.0 & 49.7 & 98.8 & 95.0 & 99.2 & 80.2 & 83.3 & 97.3 & 100.0 & 100.0 & 87.8 & 15.6 & 97.0 & 55.6 & 84.08\\
\midrule
\multicolumn{18}{l}{\textit{Policies without explicit long-term memory}}\\
\midrule
Diffusion Policy & 32.0 & 2.7 & 6.7 & 0.0 & 16.0 & 4.0 & 4.0 & 0.0 & 0.0 & 0.0 & 22.0 & 5.7 & 8.7 & 0.0 & 2.0 & 10.0 & 7.11\\
OpenVLA-OFT & 8.0 & 8.0 & 2.0 & 2.0 & 16.0 & 0.0 & 18.0 & 0.0 & 10.0 & 0.0 & 28.0 & 20.0 & 18.0 & 4.0 & 6.0 & 8.0 & 9.25\\
Current-only $\pi_{0.5}$ & 30.0 & 42.9 & 35.6 & 6.7 & 20.4 & 22.2 & 18.7 & 6.7 & 11.3 & 0.4 & 31.1 & 25.8 & 26.0 & 1.6 & 2.9 & 4.7 & 17.93\\
\midrule
\multicolumn{18}{l}{\textit{Published memory policies}}\\
\midrule
MemoryVLA & 10.0 & 17.3 & 1.3 & 0.0 & 16.0 & 8.0 & 4.7 & 4.7 & 7.3 & 0.0 & 13.3 & 4.0 & 14.0 & 0.0 & 12.0 & 1.3 & 7.12\\
SAM2Act+ & 40.0 & 76.0 & 25.3 & 0.0 & 27.3 & 32.0 & 18.0 & 26.7 & 17.3 & 5.3 & 24.7 & 20.0 & 29.3 & 0.0 & 0.0 & 0.0 & 21.37\\
MemER & 56.7 & 79.3 & 59.3 & 0.0 & 81.3 & 72.0 & \textbf{38.0} & 21.3 & \textbf{70.7} & 25.3 & 30.0 & 26.0 & 82.7 & 6.7 & 16.7 & 12.0 & 42.38\\
\midrule
\multicolumn{18}{l}{\textit{RoboMME memory variants}}\\
\midrule
GroundSG+QwenVL & 52.0 & 92.7 & 7.3 & 0.0 & \textbf{88.7} & 24.0 & 30.7 & 14.0 & 15.1 & 25.3 & 54.0 & 31.8 & 71.6 & 3.3 & 6.7 & 6.0 & 32.70\\
TokenDrop+Context & 48.7 & 85.1 & 94.7 & 3.1 & 33.8 & 31.6 & 26.2 & 16.0 & 20.7 & 17.8 & 31.1 & 25.3 & 81.3 & 4.0 & 12.7 & 20.0 & 34.50\\
TokenDrop+Modul & 34.4 & 83.6 & 86.0 & 5.3 & 28.2 & 29.3 & 28.4 & 21.3 & 21.3 & 22.0 & 59.6 & 36.0 & 62.0 & 7.1 & 32.4 & 51.6 & 38.04\\
FrameSamp+Context & 41.2 & 72.0 & 73.7 & 13.7 & 26.9 & 30.2 & 20.9 & 15.2 & 17.7 & 15.2 & 30.0 & 20.9 & 77.2 & 1.2 & 15.2 & 19.7 & 30.68\\
FrameSamp+Modul & 39.6 & 87.3 & 92.0 & 42.0 & 32.7 & 25.1 & 24.4 & 18.2 & 22.9 & \textbf{30.4} & 60.0 & 32.0 & 77.8 & 7.6 & \textbf{53.6} & \textbf{66.7} & 44.51\\
TTT+Context & 35.6 & 62.9 & 42.4 & 3.3 & 29.8 & 22.9 & 18.4 & 14.4 & 20.4 & 13.1 & 34.2 & 20.2 & 32.4 & 1.1 & 1.6 & 3.6 & 22.28\\
TTT+Expert & 34.9 & 63.8 & 41.3 & 4.0 & 31.8 & 22.4 & 19.6 & 18.0 & 12.2 & 9.6 & 34.0 & 22.9 & 33.6 & 0.9 & 3.1 & 5.6 & 22.35\\
RMT+Context & 32.4 & 56.9 & 33.6 & 5.8 & 31.3 & 10.9 & 17.3 & 2.0 & 14.0 & 3.8 & 32.0 & 29.1 & 25.8 & 2.0 & 5.6 & 8.9 & 19.46\\
RMT+Modul & 33.3 & 60.8 & 37.8 & 4.7 & 31.1 & 11.8 & 17.8 & 2.4 & 17.1 & 4.2 & 32.0 & 31.1 & 24.7 & 2.2 & 3.8 & 8.0 & 20.17\\
\midrule
\textbf{Ours} & \textbf{66.7} & \textbf{97.3} & \textbf{100.0} & \textbf{54.7} & \textbf{88.7} & \textbf{90.7} & 33.3 & \textbf{35.3} & 62.7 & 24.0 & \textbf{80.0} & \textbf{42.7} & \textbf{88.0} & \textbf{25.3} & 24.0 & 65.3 & \textbf{61.17}\\
\bottomrule
\end{tabularx}
\endgroup

\end{table}

\subsection{Main Results}
\label{sec:exp_main}

\leadpara{RoboMME.} WeaveMem achieves 61.17\% average success, outperforming all non-oracle baselines in Table~\ref{tab:robomme}. It exceeds FrameSamp+Modul by 16.66 percentage points and performs best on eleven of the 16 tasks, including one tie. The gains span counting, object permanence, and reference-based manipulation, where the current view alone cannot recover earlier events. In ButtonUnmask, success rises from 25.1\% for FrameSamp+Modul to 90.7\%; in VideoPlaceButton, it rises from 60.0\% to 80.0\%. Both tasks require earlier observations to resolve the current action. FrameSamp+Modul remains stronger on PatternLock, however, indicating that interval evidence does not solve every demonstration-following problem. \textit{Combining visual states with interval dynamics improves action across memory-dependent tasks.}

\begin{figure}[!htbp]
  \centering
  \includegraphics[width=0.95\textwidth]{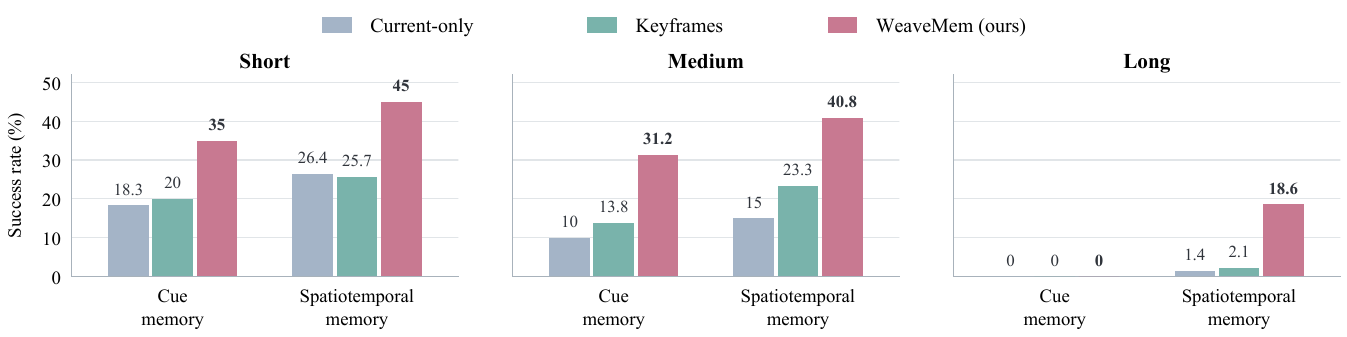}
  \caption{\captitle{Mean MIKASA success by horizon and memory type.} Short, Medium, and Long each contain ten tasks, grouped by memory type. WeaveMem improves success across all three horizons, with the largest relative gain on Long.}
  \label{fig:mikasa_tasks}
\end{figure}

\leadpara{MIKASA-Robo-VLA-30.}
WeaveMem achieves 30.67\% overall success versus 15.00\% for keyframe history, outperforming both history-free and keyframe-based policies (Fig.~\ref{fig:mikasa_tasks}). Within each horizon, cue memory groups Object, Capacity, and Prospective tasks that require recalling earlier cues; spatiotemporal memory groups Spatial, Tracking, Temporal, Sequential, and Procedural tasks that require retaining spatial relations, motion, or event order. Gains occur in both groups at short and medium horizons. On long-horizon tasks, overall success rises from 1.50\% to 13.00\%; the improvement is concentrated in spatiotemporal memory, while cue-memory tasks remain unsolved by all three policies. These results associate the long-horizon gains with retaining spatiotemporal evidence, while delayed cue use remains a challenge even with richer history.

\leadpara{Scaling with training experience.}
\label{sec:exp_scaling}
{\looseness=-1 We scale the training set from 480 to 14,400 trajectories and the update budget from 3K to 90K, keeping the number of updates per trajectory fixed (Table~\ref{tab:scaling}). At $9\times$, halving the keyframe interval from 40 to 20 frames raises success from 38.00\% to 58.50\%. WeaveMem also uses a 40-frame anchor interval and represents the intervening motion with dynamics tokens. It uses about 104 history tokens per 40 frames, 18.75\% fewer than the 128 used by the denser keyframe policy. At $0.3\times$, WeaveMem trails that policy by 0.50 percentage points. It leads by 8.38 points at $1\times$, 18.88 at $3\times$, and 26.50 at $9\times$, where it reaches 85.00\%. At matched budgets, preserving what happens between anchors yields larger gains from experience than retaining snapshots alone.\par}

\begin{table}[!htbp]
  \centering
  \begin{minipage}[t]{0.485\textwidth}
    \centering
    \caption{\captitle{Scaling with training experience.} RoboMME success (\%) at matched budgets; parentheses give KF intervals.}
    \label{tab:scaling}
    \begingroup\papertablestyle
\setlength{\tabcolsep}{2.2pt}
\begin{tabular*}{\linewidth}{@{\extracolsep{\fill}}ccccccc@{}}
\toprule
\multicolumn{3}{c}{\textbf{Training budget}} & \multicolumn{4}{c}{\textbf{Success (\%)}}\\
\cmidrule(lr){1-3}\cmidrule(lr){4-7}
Data & Traj. & Steps & Current & KF (40f) & KF (20f) & \textbf{Ours}\\\midrule
$0.3\times$ & 480 & 3K & 13.63 & \textbf{15.00} & 14.88 & 14.38\\[1.23pt]
$1\times$ & 1,600 & 10K & 18.00 & 35.00 & 41.50 & \textbf{49.88}\\[1.23pt]
$3\times$ & 4,800 & 30K & 18.50 & 39.50 & 56.38 & \textbf{75.25}\\[1.23pt]
$9\times$ & 14,400 & 90K & 17.63 & 38.00 & 58.50 & \textbf{85.00}\\
\bottomrule
\end{tabular*}\endgroup

  \end{minipage}\hfill
  \begin{minipage}[t]{0.485\textwidth}
    \centering
    \caption{\captitle{History selection at fixed block budgets.} RoboMME success over 800 episodes; latency includes KV reuse and scoring.}
    \label{tab:block_selection}
    \begingroup\papertablestyle
\setlength{\tabcolsep}{3pt}
\begin{tabularx}{\linewidth}{@{}cc*{3}{>{\centering\arraybackslash}X}@{}}
\toprule
\multirow{2}{*}{\textbf{$k$}} & \textbf{DynSelect} & \multicolumn{3}{c}{\textbf{Success (\%)} $\uparrow$}\\
\cmidrule(lr){3-5}
& (ms) $\downarrow$ & Uniform & Random & \textbf{DynSelect}\\
\midrule
2 & 82.46 & 26.00 & 28.00 & \textbf{39.13} \\
5 & 90.83 & 49.75 & 54.00 & \textbf{70.50} \\
10 & 98.89 & 72.00 & 77.88 & \textbf{81.13} \\
\midrule
Full history & 126.99 & 85.00 & 85.00 & 85.00 \\
\bottomrule
\end{tabularx}\endgroup

  \end{minipage}
\end{table}

\subsection{Inference Efficiency}
\label{sec:exp_efficiency}

\begin{figure}[t]
  \centering
  \includegraphics[width=0.96\textwidth]{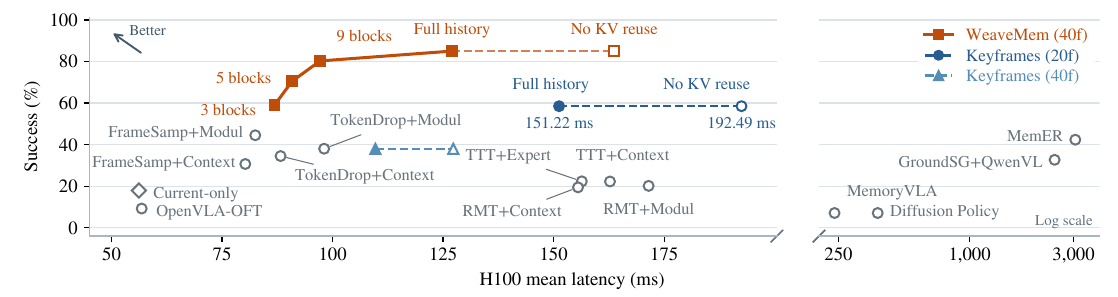}
  \caption{\captitle{Inference latency and success on RoboMME.} We compare WeaveMem and keyframe policies trained for 90K updates. Filled markers denote KV reuse and open markers denote recomputation. External baselines pair H100 timing probes with published success~\cite{robomme}.}
  \label{fig:speed}
\end{figure}

\leadpara{Inference speed and task performance.}
Figure~\ref{fig:speed} compares WeaveMem with 20-frame and 40-frame keyframe policies at 90K updates. Full-history KV reuse reduces mean latency from 163.68 to 126.99\,ms by avoiding repeated computation over stable history. Even with the cache in place, the action module still reads every block when it uses the full history. DynSelect reduces this cost by passing only the blocks most relevant to the current decision while keeping the full cache available. With nine blocks, latency falls to 97.17\,ms, yielding a $1.68\times$ speedup over full-history recomputation with a 4.75-percentage-point drop in success. Tighter budgets further reduce latency but can discard evidence needed for action. With only three blocks, WeaveMem achieves a success rate similar to that of the 20-frame keyframe policy reading its full history, at substantially lower latency.

\leadpara{History selection at fixed budgets.}
Table~\ref{tab:block_selection} compares three selection rules on all 16 RoboMME tasks using the same 800 episodes and the checkpoint trained on $9\times$ data. Random selection samples without replacement, uniform selection takes equally spaced blocks, and DynSelect ranks blocks by relevance to the current context. Each rule draws from the same candidate history and reads complete blocks in chronological order. Appendix~\ref{sec:supp_selector} details the scoring and readout settings.

DynSelect gives the highest overall success at all three budgets. At two blocks, it achieves 39.13\%, versus 28.00\% for random selection and 26.00\% for uniform spacing. The largest gain over the stronger baseline occurs at five blocks, where DynSelect improves on random selection by 16.50 percentage points. At ten blocks, DynSelect reaches 81.13\%, approaching the full-history result of 85.00\%. At five blocks, the gains extend across all four task categories, with the largest margin on Reference (Table~\ref{tab:supp_full800_selection}). This pattern shows that the overall gain is shared across memory demands.

\subsection{Ablation Studies}
\label{sec:exp_ablations}
\label{sec:exp_history}

\begin{table}[!htbp]
  \centering
  \begin{minipage}[t]{0.485\textwidth}
    \centering
    \caption{\captitle{History content and temporal grounding.} Success (\%) with different history content and time embeddings.}
    \label{tab:architecture}
    \begingroup\papertablestyle
\setlength{\tabcolsep}{2pt}
\begin{tabularx}{\linewidth}{@{}l*{5}{>{\centering\arraybackslash}X}@{}}
\toprule
\multirow{2}{*}{\textbf{Variant}} & \multicolumn{4}{c}{\textbf{Category (\%)}} & \multirow{2}{*}{\textbf{Avg.}}\\
\cmidrule(lr){2-5}
& Count. & Perm. & Ref. & Imit. & \\
\midrule
Current-only $\pi_{0.5}$ & 27.00 & 11.00 & 15.50 & 10.00 & 15.88\\
Keyframes only & 48.00 & 49.00 & 46.50 & 34.00 & 44.38\\
Dynamics only & 77.50 & 23.50 & 34.50 & 40.00 & 43.88\\
W/o dynamics time & 81.00 & 53.00 & 41.50 & 37.50 & 53.25\\
\textbf{Complete} & \textbf{83.00} & \textbf{53.50} & \textbf{55.00} & \textbf{49.50} & \textbf{60.25}\\
\bottomrule
\end{tabularx}\endgroup

  \end{minipage}\hfill
  \begin{minipage}[t]{0.485\textwidth}
    \centering
    \caption{\captitle{Keyframe density and memory cost.} Success (\%) and history tokens per 20\,s across keyframe and anchor intervals.}
    \label{tab:keyframe_interval}
    \begingroup\papertablestyle
\setlength{\tabcolsep}{3pt}
\begin{tabularx}{\linewidth}{@{}c*{4}{>{\centering\arraybackslash}X}@{}}
\toprule
\textbf{Interval} & \multicolumn{2}{c}{\textbf{Keyframes}} & \multicolumn{2}{c}{\textbf{WeaveMem}}\\
\cmidrule(lr){2-3}\cmidrule(lr){4-5}
(frames) & Tokens & Success & Tokens & Success\\
\midrule
20 & 1280 & 51.00 & 1680 & 58.13\\[3.5pt]
40 & 640 & 44.38 & 1040 & \textbf{60.25}\\[3.5pt]
60 & 427 & 43.00 & 827 & 54.25\\[3.5pt]
80 & 320 & 33.50 & 720 & 53.88\\
\bottomrule
\end{tabularx}\endgroup

  \end{minipage}
\end{table}

\leadpara{History content and temporal grounding.}
Adding interval dynamics improves success by 15.88 percentage points over keyframe history, with gains in all four task categories (Table~\ref{tab:architecture}). Removing dynamics time embeddings reduces success from 60.25\% to 53.25\%. The dynamics-only reference reaches 43.88\%, suggesting that interval tokens alone do not replace visual state references. Visual anchors provide scene references, while time embeddings relate interval changes to those states. In particular, removing dynamics time embeddings reduces Reference success from 55.0\% to 41.5\% and Imitation from 49.5\% to 37.5\%. These categories require relating observations to event order, supporting both interval content and its temporal grounding.

\leadpara{Keyframe density and memory cost.}
Denser keyframe sampling improves the snapshot-only baseline, but increases the number of history tokens (Table~\ref{tab:keyframe_interval}). With 40-frame anchors, WeaveMem achieves 60.25\% success versus 51.00\% for the 20-frame keyframe baseline, using 18.75\% fewer history tokens even after accounting for dynamics tokens. The best result uses a moderate interval rather than the densest configuration. Wider intervals also lose success, indicating that dynamics tokens still need sufficient scene references. The useful trade-off is to preserve intervening changes without spending the entire memory budget on additional snapshots.

\begin{table}[t]
  \centering
  \caption{\captitle{Dynamics representations: reconstruction and action.} We evaluate full-video and changed-region reconstruction alongside policy success. Parenthesized values give percentage-point gains over keyframes. MAE uses the 0--255 scale, and feature errors are encoder-specific. N/A denotes unavailable pixel metrics without a pixel decoder; --- denotes variants without latent reconstruction.}
  \label{tab:representation}
  \begingroup\widepapertablestyle
\begin{tabularx}{\textwidth}{@{}p{96pt}*{8}{>{\centering\arraybackslash}X}>{\centering\arraybackslash}p{78pt}@{}}\toprule
\multirow{2}{*}{\textbf{Dynamics extractor}} & \multicolumn{3}{c}{\textbf{Full video}} & \multicolumn{3}{c}{\textbf{Changed regions}} & \multicolumn{2}{c}{\textbf{Features} ($\times10^{-3}$)} & \multicolumn{1}{c}{\textbf{Policy}}\\
\cmidrule(lr){2-4}\cmidrule(lr){5-7}\cmidrule(lr){8-9}\cmidrule(lr){10-10}
& PSNR$\uparrow$ & SSIM$\uparrow$ & MAE$\downarrow$ & PSNR$\uparrow$ & SSIM$\uparrow$ & MAE$\downarrow$ & MSE$\downarrow$ & L1$\downarrow$ & Success (\%)$\uparrow$\\\midrule
\textbf{DynEx (ours)} & 25.52 & 0.65 & 9.14 & 20.49 & 0.63 & 15.49 & 9.10 & 32.80 & \textbf{60.25 (+15.88)}\\
Wan2.1 & 27.54 & 0.83 & 6.20 & 18.73 & 0.58 & 18.79 & 4.24 & 24.78 & 56.38 (+12.00)\\
SigLIP & \NA & \NA & \NA & \NA & \NA & \NA & 71.87 & 174.65 & 54.13 (+9.75)\\
SVD base & 25.18 & 0.64 & 9.43 & 19.47 & 0.58 & 17.53 & 14.25 & 38.67 & 52.88 (+8.50)\\
VAE delta & --- & --- & --- & --- & --- & --- & --- & --- & 51.88 (+7.50)\\
\midrule
None (keyframes only) & --- & --- & --- & --- & --- & --- & --- & --- & 44.38\\\bottomrule
\end{tabularx}\endgroup

\end{table}

\leadpara{Dynamics representation.}
\label{sec:exp_dynamics}
All four learned dynamics representations improve over keyframe history (Table~\ref{tab:representation}). The SVD-based DynEx achieves the highest policy success, 60.25\%. Although Wan2.1 reconstructs the full video more accurately, DynEx has higher changed-region PSNR and policy success than Wan2.1. Better whole-video reconstruction does not necessarily yield better action performance; preserving changes is also important.

A simple VAE-delta representation also improves success by 7.50 percentage points over keyframes, while DynEx adds a further 8.38 points. Encoder-specific reconstruction and training configurations are detailed in Appendices~\ref{sec:supp_reconstruction} and~\ref{sec:supp_implementation}. The gains across representations support interval dynamics as a useful memory component beyond a particular encoder. The delta baseline shows that interval information helps without learned compression; DynEx improves its value for downstream action.

\subsection{Qualitative Analysis}
\begin{figure}[htbp]
  \centering
  \includegraphics[width=0.99\textwidth]{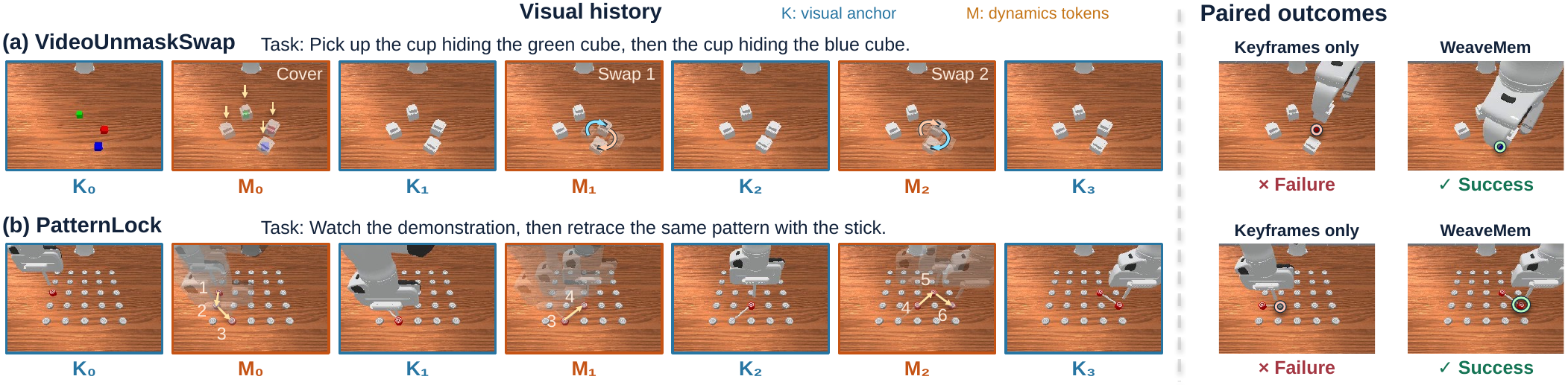}
  \caption{\captitle{Interval dynamics provide evidence for history-dependent action.} VideoUnmaskSwap and PatternLock require tracking cup exchanges and reproducing a demonstrated route, respectively. The left panels interleave visual anchors with intervening changes; the right panels compare keyframe-only and WeaveMem outcomes. Overlays highlight motion and contact order.}
  \label{fig:interval_evidence}
\end{figure}

\begin{figure}[t]
  \centering
  \includegraphics[width=0.99\textwidth]{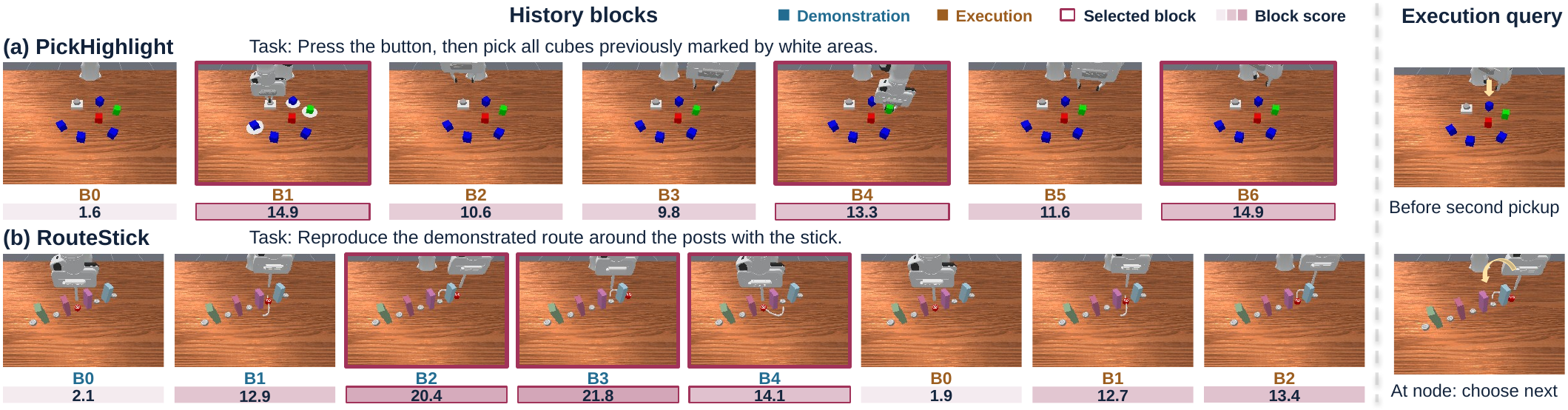}
  \caption{\captitle{Accessing history for the current action.} PickHighlight requires recalling earlier target cues, while RouteStick requires relating the demonstrated route to execution progress. Blue and orange block IDs denote demonstration and execution history. Darker pink strips indicate higher block scores, and magenta outlines mark selected blocks. The current execution observation appears on the right.}
  \label{fig:history_access}
\end{figure}

Figures~\ref{fig:interval_evidence} and~\ref{fig:history_access} illustrate how visual memory preserves events between scene states and makes relevant evidence available for later decisions.

\leadpara{Preserving interval dynamics.}
In VideoUnmaskSwap (Fig.~\ref{fig:interval_evidence}), colored cubes are visible before being covered. After the cups exchange positions, choosing which cup to lift requires tracking each cube's covering cup. The intervals Cover, Swap 1, and Swap 2 link the initial cube identities to the final cup positions despite visual occlusion.

{\looseness=-1 In PatternLock, the relevant evidence is the order of stick contacts along the demonstrated route. The annotated intervals show how the stick moves between contacts that fall between successive anchors. Isolated anchor views can leave the order of these contacts ambiguous. In the paired rollouts, WeaveMem succeeds on both tasks and the keyframe-only policy fails on both. These examples illustrate how retaining changes between anchors can support object tracking through occlusion and reproduction of the demonstrated contact order when earlier events are no longer visible.\par}

\leadpara{Accessing relevant history.}
Before the second pickup in PickHighlight (Fig.~\ref{fig:history_access}), the current view shows the cubes after their white target markings have disappeared. The selected execution blocks include $B_1$, where the markings are visible, and $B_4$ and $B_6$, which show later stages of execution. The earlier block $B_1$ and the most recent history block $B_6$ both score 14.9, illustrating how an earlier cue can be retrieved alongside recent context.

In RouteStick, the current execution view shows the stick at a route node. The selected demonstration blocks $B_2$--$B_4$ contain route segments that provide a reference for relating the current position to the demonstrated path and choosing the next move. By conditioning block selection on the current context, DynSelect lets WeaveMem focus action readout on the evidence relevant to each decision, whether it comes from earlier execution or the demonstration.

\subsection{Real-Robot Experiments}
\label{sec:exp_real_robot}

\begin{figure}[htbp]
  \centering
  \includegraphics[width=0.98\textwidth]{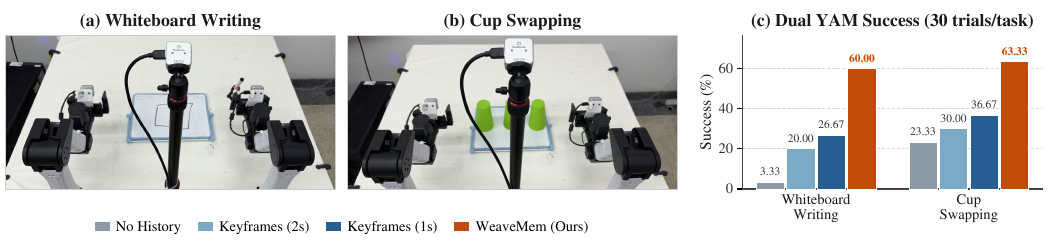}
  \caption{\captitle{Real-robot setups and task success on Dual YAM.} Measured success over 30 trials per policy and task.}
  \label{fig:real_robot_setup}
\end{figure}

{\looseness=-1 We validate real-world transfer on a bimanual Dual YAM robot across two memory-dependent tasks (Fig.~\ref{fig:real_robot_setup}): \emph{whiteboard writing} (reproducing a demonstrated pen trajectory) and \emph{cup swapping} (lifting the cup hiding a red block after three identical cups exchange positions). All policies fine-tune $\pi_{0.5}$ jointly on both tasks for 10K updates from 100 recordings per task at 30\,Hz (Appendix~\ref{sec:supp_implementation}). Over 30 trials per policy and task, denser 1\,s keyframes gain 6.67 points over 2\,s keyframes on both tasks; at a comparable history-token budget, replacing half of those snapshots with DynEx interval dynamics (2\,s anchors) raises success from 26.67\% to 60.00\% on writing and from 36.67\% to 63.33\% on cup swapping (rollouts in Appendix~\ref{sec:supp_real_robot}).\par}

\section{Conclusion}
{\looseness=-1 We presented WeaveMem, which organizes past observations into streaming memory for history-dependent action. Its memory pairs visual anchors with compact interval dynamics extracted by DynEx, preserving both scene states and evidence of what happened between them. This block structure supports incremental updates and reuse of cached history features and key--value states, while the training-free DynSelect module reduces the history read by the action module. Experiments on RoboMME, MIKASA-Robo-VLA-30, and a physical Dual YAM bimanual robot show improved success over keyframe-only memory, and joint data--compute scaling reveals further gains from training experience. These results support a shared memory unit that connects construction with selective access while keeping scene states and interval changes together. Future work will study longer interactions and more efficient dynamics extraction.\par}

\FloatBarrier
\clearpage
{\small\setstretch{1.075}\raggedright
\Urlmuskip=0mu plus 1mu\relax
\expandafter\def\expandafter\UrlBreaks\expandafter{\UrlBreaks\do\/\do-\do\_\do\.\do\=\do\?\do\&}
\setlength{\bibsep}{1.15pt plus 0.3pt minus 0.3pt}
\bibliographystyle{unsrtnat}
\bibliography{references}

\begin{thebibliography}{44}
\providecommand{\natexlab}[1]{#1}
\providecommand{\url}[1]{\texttt{#1}}
\expandafter\ifx\csname urlstyle\endcsname\relax
  \providecommand{\doi}[1]{doi: #1}\else
  \providecommand{\doi}{doi: \begingroup \urlstyle{rm}\Url}\fi

\bibitem[Kim et~al.(2025{\natexlab{a}})Kim, Pertsch, Karamcheti, Xiao,
  Balakrishna, Nair, Rafailov, Foster, Sanketi, Vuong, Kollar, Burchfiel,
  Tedrake, Sadigh, Levine, Liang, and Finn]{openvla}
Moo~Jin Kim, Karl Pertsch, Siddharth Karamcheti, Ted Xiao, Ashwin Balakrishna,
  Suraj Nair, Rafael Rafailov, Ethan~P. Foster, Pannag~R. Sanketi, Quan Vuong,
  Thomas Kollar, Benjamin Burchfiel, Russ Tedrake, Dorsa Sadigh, Sergey Levine,
  Percy Liang, and Chelsea Finn.
\newblock {OpenVLA}: An open-source vision-language-action model.
\newblock In \emph{Proceedings of the 8th Conference on Robot Learning}, volume
  270 of \emph{Proceedings of Machine Learning Research}, pages 2679--2713,
  2025{\natexlab{a}}.
\newblock URL \url{https://proceedings.mlr.press/v270/kim25c.html}.

\bibitem[Black et~al.(2025{\natexlab{a}})Black, Brown, Driess, Esmail, Equi,
  Finn, Fusai, Groom, Hausman, Ichter, Jakubczak, Jones, Ke, Levine, Li-Bell,
  Mothukuri, Nair, Pertsch, Shi, Smith, Tanner, Vuong, Walling, Wang, and
  Zhilinsky]{pi0}
Kevin Black, Noah Brown, Danny Driess, Adnan Esmail, Michael~Robert Equi,
  Chelsea Finn, Niccolo Fusai, Lachy Groom, Karol Hausman, Brian Ichter, Szymon
  Jakubczak, Tim Jones, Liyiming Ke, Sergey Levine, Adrian Li-Bell, Mohith
  Mothukuri, Suraj Nair, Karl Pertsch, Lucy~Xiaoyang Shi, Laura Smith, James
  Tanner, Quan Vuong, Anna Walling, Haohuan Wang, and Ury Zhilinsky.
\newblock $\pi_0$: A vision-language-action flow model for general robot
  control.
\newblock In \emph{Proceedings of Robotics: Science and Systems},
  2025{\natexlab{a}}.
\newblock \doi{10.15607/RSS.2025.XXI.010}.
\newblock URL \url{https://roboticsproceedings.org/rss21/p010.html}.

\bibitem[Black et~al.(2025{\natexlab{b}})Black, Brown, Darpinian, Dhabalia,
  Driess, Esmail, Equi, Finn, Fusai, Galliker, Ghosh, Groom, Hausman, Ichter,
  Jakubczak, Jones, Ke, LeBlanc, Levine, Li-Bell, Mothukuri, Nair, Pertsch,
  Ren, Shi, Smith, Springenberg, Stachowicz, Tanner, Vuong, Walke, Walling,
  Wang, Yu, and Zhilinsky]{pi05}
Kevin Black, Noah Brown, James Darpinian, Karan Dhabalia, Danny Driess, Adnan
  Esmail, Michael~Robert Equi, Chelsea Finn, Niccolo Fusai, Manuel~Y. Galliker,
  Dibya Ghosh, Lachy Groom, Karol Hausman, Brian Ichter, Szymon Jakubczak, Tim
  Jones, Liyiming Ke, Devin LeBlanc, Sergey Levine, Adrian Li-Bell, Mohith
  Mothukuri, Suraj Nair, Karl Pertsch, Allen~Z. Ren, Lucy~Xiaoyang Shi, Laura
  Smith, Jost~Tobias Springenberg, Kyle Stachowicz, James Tanner, Quan Vuong,
  Homer Walke, Anna Walling, Haohuan Wang, Lili Yu, and Ury Zhilinsky.
\newblock $\pi_{0.5}$: A vision-language-action model with open-world
  generalization.
\newblock In \emph{Proceedings of the 9th Conference on Robot Learning}, volume
  305 of \emph{Proceedings of Machine Learning Research}, pages 17--40,
  2025{\natexlab{b}}.
\newblock URL \url{https://proceedings.mlr.press/v305/black25a.html}.

\bibitem[Ye et~al.(2026)Ye, Gao, Yang, Zheng, Wang, Chen, Chen, Chen, Liu, and
  Jia]{starvla}
Jinhui Ye, Ning Gao, Senqiao Yang, Jinliang Zheng, Zixuan Wang, Yuxin Chen,
  Pengguang Chen, Yilun Chen, Shu Liu, and Jiaya Jia.
\newblock Less is more: Reducing complexity in vision-language-action systems.
\newblock In \emph{European Conference on Computer Vision (ECCV)}, 2026.
\newblock URL \url{https://arxiv.org/abs/2604.11757}.

\bibitem[Li et~al.(2026)Li, Wang, Ding, Yang, Chen, Tian, Hu, Wang, Lin, Zhao,
  Liu, and Pang]{robointer}
Hao Li, Ziqin Wang, Zihan Ding, Shuai Yang, Yilun Chen, Yang Tian, Xiaolin Hu,
  Tai Wang, Dahua Lin, Feng Zhao, Si~Liu, and Jiangmiao Pang.
\newblock {RoboInter}: A holistic intermediate representation suite towards
  robotic manipulation.
\newblock In \emph{International Conference on Learning Representations
  (ICLR)}, 2026.
\newblock URL
  \url{https://proceedings.iclr.cc/paper_files/paper/2026/hash/b81d83165e3145a2e7d33bb5e33ea913-Abstract-Conference.html}.

\bibitem[Zitkovich et~al.(2023)Zitkovich, Yu, Xu, et~al.]{rt2}
Brianna Zitkovich, Tianhe Yu, Sichun Xu, et~al.
\newblock {RT-2}: Vision-language-action models transfer web knowledge to
  robotic control.
\newblock In \emph{Proceedings of the 7th Conference on Robot Learning}, pages
  2165--2183, 2023.
\newblock URL \url{https://proceedings.mlr.press/v229/zitkovich23a.html}.

\bibitem[Kim et~al.(2025{\natexlab{b}})Kim, Finn, and Liang]{openvlaoft}
Moo~Jin Kim, Chelsea Finn, and Percy Liang.
\newblock Fine-tuning vision-language-action models: Optimizing speed and
  success.
\newblock In \emph{Proceedings of Robotics: Science and Systems},
  2025{\natexlab{b}}.
\newblock URL \url{https://roboticsproceedings.org/rss21/p017.html}.

\bibitem[Qu et~al.(2025)Qu, Song, Chen, Yao, Ye, Gu, Wang, Ding, Zhao, Wang,
  and Li]{spatialvla}
Delin Qu, Haoming Song, Qizhi Chen, Yuanqi Yao, Xinyi Ye, Jiayuan Gu, Zhigang
  Wang, Yan Ding, Bin Zhao, Dong Wang, and Xuelong Li.
\newblock {SpatialVLA}: Exploring spatial representations for
  visual-language-action models.
\newblock In \emph{Proceedings of Robotics: Science and Systems}, 2025.
\newblock URL \url{https://roboticsproceedings.org/rss21/p011.html}.

\bibitem[Dai et~al.(2026)Dai, Fu, Lee, Liu, Zhang, Yang, Finn, Fazeli, and
  Chai]{robomme}
Yinpei Dai, Hongze Fu, Jayjun Lee, Yuejiang Liu, Haoran Zhang, Jianing Yang,
  Chelsea Finn, Nima Fazeli, and Joyce Chai.
\newblock {RoboMME}: Benchmarking and understanding memory for robotic
  generalist policies.
\newblock In \emph{Proceedings of the 43rd International Conference on Machine
  Learning (ICML)}, pages 22396--22450, 2026.
\newblock URL \url{https://proceedings.mlr.press/v306/dai26c.html}.

\bibitem[Cherepanov et~al.(2026{\natexlab{a}})Cherepanov, Kachaev, Kovalev, and
  Panov]{mikasarobo}
Egor Cherepanov, Nikita Kachaev, Alexey Kovalev, and Aleksandr Panov.
\newblock Memory, benchmark \& robots: A benchmark for solving complex tasks
  with reinforcement learning.
\newblock In \emph{International Conference on Learning Representations
  (ICLR)}, 2026{\natexlab{a}}.
\newblock URL
  \url{https://proceedings.iclr.cc/paper_files/paper/2026/hash/1088fffae5f2aa8c8324e4f45f62248d-Abstract-Conference.html}.

\bibitem[Chen et~al.(2026)Chen, Wang, Li, Qin, Shi, Li, Hu, Zhang, Wang, Chen,
  Wang, Wang, Yang, Xu, Wu, Mu, Yang, Dong, and Luo]{rmbench}
Tianxing Chen, Yuran Wang, Mingleyang Li, Yan Qin, Hao Shi, Zixuan Li, Yifan
  Hu, Yingsheng Zhang, Kaixuan Wang, Yue Chen, Hongcheng Wang, Junjie Wang,
  Tianhang Yang, Renjing Xu, Ruihai Wu, Yao Mu, Yaodong Yang, Hao Dong, and
  Ping Luo.
\newblock {RMBench}: Memory-dependent robotic manipulation benchmark with
  insights into policy design.
\newblock \emph{arXiv preprint arXiv:2603.01229}, 2026.
\newblock URL \url{https://arxiv.org/abs/2603.01229}.

\bibitem[Chung et~al.(2026)Chung, Hanyu, Nguyen, Le, Bumgarner, Nguyen, V{\~o},
  Yamazaki, Rainwater, Kieu, Nguyen, and Le]{liberomem}
Nhat Chung, Taisei Hanyu, Toan Nguyen, Huy Le, Frederick Bumgarner, Duy Minh~Ho
  Nguyen, Khoa V{\~o}, Kashu Yamazaki, Chase Rainwater, Tung Kieu, Anh Nguyen,
  and Ngan Le.
\newblock Rethinking progression of memory state in robotic manipulation: An
  object-centric perspective.
\newblock In \emph{Proceedings of the AAAI Conference on Artificial
  Intelligence}, 2026.
\newblock URL \url{https://ojs.aaai.org/index.php/AAAI/article/view/37337}.

\bibitem[Fang et~al.(2025)Fang, Grotz, Pumacay, Wang, Fox, Krishna, and
  Duan]{sam2act}
Haoquan Fang, Markus Grotz, Wilbert Pumacay, Yi~Ru Wang, Dieter Fox, Ranjay
  Krishna, and Jiafei Duan.
\newblock {SAM2Act}: Integrating visual foundation model with a memory
  architecture for robotic manipulation.
\newblock In \emph{Proceedings of the 42nd International Conference on Machine
  Learning}, pages 15925--15942, 2025.
\newblock URL \url{https://proceedings.mlr.press/v267/fang25c.html}.

\bibitem[Li et~al.(2024)Li, Liu, Zhang, Yu, Xu, Wu, Cheang, Jing, Zhang, Liu,
  Li, and Kong]{roboflamingo}
Xinghang Li, Minghuan Liu, Hanbo Zhang, Cunjun Yu, Jie Xu, Hongtao Wu, Chilam
  Cheang, Ya~Jing, Weinan Zhang, Huaping Liu, Hang Li, and Tao Kong.
\newblock Vision-language foundation models as effective robot imitators.
\newblock In \emph{International Conference on Learning Representations
  (ICLR)}, 2024.
\newblock URL
  \url{https://proceedings.iclr.cc/paper_files/paper/2024/hash/71639c317fb0bf398835627b4418693e-Abstract-Conference.html}.

\bibitem[Koo et~al.(2026)Koo, Choi, Kim, Lee, Kim, Seo, and Shin]{hamlet}
Myungkyu Koo, Daewon Choi, Taeyoung Kim, Kyungmin Lee, Changyeon Kim, Younggyo
  Seo, and Jinwoo Shin.
\newblock {HAMLET}: Switch your vision-language-action model into a
  history-aware policy.
\newblock In \emph{International Conference on Learning Representations
  (ICLR)}, 2026.
\newblock URL
  \url{https://proceedings.iclr.cc/paper_files/paper/2026/hash/a639a4090ec51a2761471401bd6d9fcc-Abstract-Conference.html}.

\bibitem[Jiang et~al.(2026)Jiang, Chebotar, Zheng, Hu, Ge, Wu, Dai, Reed,
  Fei-Fei, Zhu, and Fan]{robottt}
Yunfan Jiang, Yevgen Chebotar, Ruijie Zheng, Fengyuan Hu, Yunhao Ge, Jimmy Wu,
  Tianyuan Dai, Scott Reed, Li~Fei-Fei, Yuke Zhu, and Linxi Fan.
\newblock {RoboTTT}: Context scaling for robot policies.
\newblock In \emph{Conference on Robot Learning (CoRL)}, 2026.
\newblock URL \url{https://research.nvidia.com/labs/gear/robottt/}.

\bibitem[Torne et~al.(2026)Torne, Pertsch, Walke, Vedder, Nair, Ichter, Ren,
  Wang, Tang, Stachowicz, Dhabalia, Equi, Vuong, Springenberg, Levine, Finn,
  and Driess]{mem}
Marcel Torne, Karl Pertsch, Homer Walke, Kyle Vedder, Suraj Nair, Brian Ichter,
  Allen~Z. Ren, Haohuan Wang, Jiaming Tang, Kyle Stachowicz, Karan Dhabalia,
  Michael Equi, Quan Vuong, Jost~Tobias Springenberg, Sergey Levine, Chelsea
  Finn, and Danny Driess.
\newblock {MEM}: Multi-scale embodied memory for vision language action models.
\newblock In \emph{Conference on Robot Learning (CoRL)}, 2026.
\newblock URL \url{https://www.pi.website/research/memory}.

\bibitem[Ji et~al.(2026)Ji, Wang, Qian, Yu, Tian, Fei, Gong, and Qiu]{hime}
Li~Ji, Siyin Wang, Pengfang Qian, Xiaopeng Yu, Yihai Tian, Zhaoye Fei, Jingjing
  Gong, and Xipeng Qiu.
\newblock {HiMe}: Hierarchical embodied memory for long-horizon
  vision-language-action control.
\newblock In \emph{Proceedings of the 43rd International Conference on Machine
  Learning}, pages 51611--51631, 2026.
\newblock URL \url{https://proceedings.mlr.press/v306/ji26k.html}.

\bibitem[Sridhar et~al.(2026)Sridhar, Pan, Sharma, and Finn]{memer}
Ajay Sridhar, Jennifer Pan, Satvik Sharma, and Chelsea Finn.
\newblock Scaling up memory for robotic control via experience retrieval.
\newblock In \emph{International Conference on Learning Representations
  (ICLR)}, 2026.
\newblock URL
  \url{https://proceedings.iclr.cc/paper_files/paper/2026/hash/9da515b1ad19d032a7398f00f5ff9b0c-Abstract-Conference.html}.

\bibitem[Yang et~al.(2026)Yang, Tu, Yang, Mao, Dong, Chen, Peng, Xiong, Cao,
  Dai, Zhou, Mu, and Wang]{eventvla}
Ganlin Yang, Zhangzheng Tu, Yuqiang Yang, Sitong Mao, Junyi Dong, Tianxing
  Chen, Jiaqi Peng, Jing Xiong, Jiafei Cao, Jifeng Dai, Wengang Zhou, Yao Mu,
  and Tai Wang.
\newblock {EventVLA}: Event-driven visual evidence memory for long-horizon
  vision-language-action policies.
\newblock In \emph{Conference on Robot Learning (CoRL)}, 2026.
\newblock URL \url{https://openreview.net/forum?id=8FGH4qAdNB}.

\bibitem[Wang et~al.(2026)Wang, Shi, Ni, Yang, Li, Su, Lin, and Li]{nativemem}
Ziye Wang, Modi Shi, Chaojun Ni, Jiazhi Yang, Mengdi Li, Zhizhong Su, Tianwei
  Lin, and Hongyang Li.
\newblock {NativeMEM}: Native memory compression for long-horizon robotic
  manipulation.
\newblock In \emph{Conference on Robot Learning (CoRL)}, 2026.
\newblock URL \url{https://openreview.net/forum?id=hJv9yhbgxR}.

\bibitem[Shi et~al.(2026)Shi, Xie, Liu, Sun, Liu, Wang, Zhou, Fan, Zhang, and
  Huang]{memoryvla}
Hao Shi, Bin Xie, Yingfei Liu, Lin Sun, Fengrong Liu, Tiancai Wang, Erjin Zhou,
  Haoqiang Fan, Xiangyu Zhang, and Gao Huang.
\newblock {MemoryVLA}: Perceptual-cognitive memory in vision-language-action
  models for robotic manipulation.
\newblock In \emph{International Conference on Learning Representations
  (ICLR)}, 2026.
\newblock URL \url{https://openreview.net/forum?id=54U3XHf7qq}.

\bibitem[Wen et~al.(2025)Wen, Zhu, Li, Tang, Shen, and Feng]{dexvla}
Junjie Wen, Yichen Zhu, Jinming Li, Zhibin Tang, Chaomin Shen, and Feifei Feng.
\newblock {DexVLA}: Vision-language model with plug-in diffusion expert for
  general robot control.
\newblock In \emph{Proceedings of the 9th Conference on Robot Learning}, pages
  3094--3114, 2025.
\newblock URL \url{https://proceedings.mlr.press/v305/wen25b.html}.

\bibitem[Liu et~al.(2026)Liu, Chen, Liu, An, Zhang, Gu, Li, Guo, Chen, Liu,
  Hou, Zhao, Zhou, Heng, and Zhang]{hybridvla}
Jiaming Liu, Hao Chen, Zhuoyang Liu, Pengju An, Renrui Zhang, Chenyang Gu,
  Xiaoqi Li, Ziyu Guo, Sixiang Chen, Mengzhen Liu, Chengkai Hou, Mengdi Zhao,
  Kaichen Zhou, Pheng-Ann Heng, and Shanghang Zhang.
\newblock {HybridVLA}: Collaborative diffusion and autoregression in a unified
  vision-language-action model.
\newblock In \emph{International Conference on Learning Representations
  (ICLR)}, 2026.
\newblock URL \url{https://openreview.net/pdf?id=H1KDMNOKQn}.

\bibitem[Zheng et~al.(2026)Zheng, Li, Wang, Liu, Kang, Feng, Zheng, Zou, Chen,
  Zeng, Zhang, Pang, Liu, Wang, and Zhan]{xvla}
Jinliang Zheng, Jianxiong Li, Zhihao Wang, Dongxiu Liu, Xirui Kang, Yuchun
  Feng, Yinan Zheng, Jiayin Zou, Yilun Chen, Jia Zeng, Ya-Qin Zhang, Jiangmiao
  Pang, Jingjing Liu, Tai Wang, and Xianyu Zhan.
\newblock {X-VLA}: Soft-prompted transformer as scalable cross-embodiment
  vision-language-action model.
\newblock In \emph{International Conference on Learning Representations
  (ICLR)}, 2026.
\newblock URL \url{https://openreview.net/pdf?id=kt51kZH4aG}.

\bibitem[Wu et~al.(2026)Wu, Lu, Wang, Yang, Liu, Wang, Zhu, Sun, Wang, Ma, Ren,
  Zhang, Yu, Zhao, Zhou, Qiu, Xiong, Wang, Wang, Cheng, Li, Huang, Zhu, Shen,
  and Zheng]{lingbotvla}
Wei Wu, Fan Lu, Yunnan Wang, Shuai Yang, Shi Liu, Fangjing Wang, Qian Zhu,
  He~Sun, Yong Wang, Shuailei Ma, Yiyu Ren, Kejia Zhang, Hui Yu, Jingmei Zhao,
  Shuai Zhou, Zhenqi Qiu, Houlong Xiong, Ziyu Wang, Zechen Wang, Ran Cheng,
  Yong-Lu Li, Yongtao Huang, Xing Zhu, Yujun Shen, and Kecheng Zheng.
\newblock A pragmatic {VLA} foundation model.
\newblock \emph{arXiv preprint arXiv:2601.18692}, 2026.
\newblock URL \url{https://arxiv.org/abs/2601.18692}.

\bibitem[{NVIDIA} et~al.(2025){NVIDIA}, Bjorck, Casta{\~n}eda, Cherniadev, Da,
  Ding, Fan, Fang, Fox, et~al.]{grootn1}
{NVIDIA}, Johan Bjorck, Fernando Casta{\~n}eda, Nikita Cherniadev, Xingye Da,
  Runyu Ding, Linxi Fan, Yu~Fang, Dieter Fox, et~al.
\newblock {GR00T N1}: An open foundation model for generalist humanoid robots.
\newblock \emph{arXiv preprint arXiv:2503.14734}, 2025.
\newblock URL \url{https://arxiv.org/abs/2503.14734}.

\bibitem[Cai et~al.(2026)Cai, Cai, Cao, Chen, He, Jiang, Li, Li, Li, Liu, Lu,
  Lv, Ma, Pang, Qiao, Qiu, Shen, Shi, Tian, Wang, Wang, Wang, Wang, Wei, Wu,
  Xie, Xing, Yang, Yang, Yu, Yuan, Zeng, Zhang, Zhang, Zhang, Zhaxi, Zhou,
  Zhou, Zhou, Zhu, Zhu, and Zhu]{internvlaa1}
Junhao Cai, Zetao Cai, Jiafei Cao, Yilun Chen, Zeyu He, Lei Jiang, Hang Li,
  Hengjie Li, Yang Li, Yufei Liu, Yanan Lu, Qi~Lv, Haoxiang Ma, Jiangmiao Pang,
  Yu~Qiao, Zherui Qiu, Yanqing Shen, Xu~Shi, Yang Tian, Bolun Wang, Hanqing
  Wang, Jiaheng Wang, Tai Wang, Xueyuan Wei, Chao Wu, Yiman Xie, Boyang Xing,
  Yuqiang Yang, Yuyin Yang, Qiaojun Yu, Feng Yuan, Jia Zeng, Jingjing Zhang,
  Shenghan Zhang, Shi Zhang, Zhuoma Zhaxi, Bowen Zhou, Yuanzhen Zhou, Yunsong
  Zhou, Hongrui Zhu, Yangkun Zhu, and Yuchen Zhu.
\newblock {InternVLA-A1}: Unifying understanding, generation and action for
  robotic manipulation.
\newblock \emph{arXiv preprint arXiv:2601.02456}, 2026.
\newblock URL \url{https://arxiv.org/abs/2601.02456}.

\bibitem[Hanyu et~al.(2026)Hanyu, Chung, Le, Nguyen, Ikebe, Gunderman, Nguyen,
  Vo, Kieu, Yamazaki, Rainwater, Nguyen, and Le]{slotvla}
Taisei Hanyu, Nhat Chung, Huy Le, Toan Nguyen, Yuki Ikebe, Anthony Gunderman,
  Ho~Minh~Duy Nguyen, Khoa Vo, Tung Kieu, Kashu Yamazaki, Chase Rainwater, Anh
  Nguyen, and Ngan Le.
\newblock {SlotVLA}: Towards modeling of object-relation representations in
  robotic manipulation.
\newblock In \emph{IEEE International Conference on Robotics and Automation
  (ICRA)}, 2026.
\newblock URL
  \url{https://www.dfki.de/en/web/research/projects-and-publications/publication/16750}.

\bibitem[Gao et~al.(2026)Gao, Liu, Li, and Song]{gmp}
Yihuai Gao, Jeff~Jinyun Liu, Shuang Li, and Shuran Song.
\newblock Gated memory policy: In-context memorization and adaptation.
\newblock In \emph{Conference on Robot Learning (CoRL)}, 2026.
\newblock URL \url{https://openreview.net/forum?id=TZM6J864Lf}.

\bibitem[Zhang et~al.(2025)Zhang, Chen, Xu, Huang, Zhou, Yuan, Cai, Huang,
  Quan, Xu, and Zhang]{fourdvla}
Jiahui Zhang, Yurui Chen, Yueming Xu, Ze~Huang, Yanpeng Zhou, Yu-Jie Yuan,
  Xinyue Cai, Guowei Huang, Xingyue Quan, Hang Xu, and Li~Zhang.
\newblock {4D-VLA}: Spatiotemporal vision-language-action pretraining with
  cross-scene calibration.
\newblock In \emph{Advances in Neural Information Processing Systems}, 2025.
\newblock URL
  \url{https://proceedings.neurips.cc/paper_files/paper/2025/hash/30b9c38b9ebeee281cd2bc41d39bf0e7-Abstract-Conference.html}.

\bibitem[Ni et~al.(2026)Ni, Chen, Wang, Zhu, Zheng, Wang, Chen, Zhao, Li, Dong,
  Zhang, Ye, Wang, Huang, and Mei]{swiftvla}
Chaojun Ni, Cheng Chen, Xiaofeng Wang, Zheng Zhu, Wenzhao Zheng, Boyuan Wang,
  Tianrun Chen, Guosheng Zhao, Haoyun Li, Zhehao Dong, Qiang Zhang, Yun Ye,
  Yang Wang, Guan Huang, and Wenjun Mei.
\newblock {SwiftVLA}: Unlocking spatiotemporal dynamics for lightweight {VLA}
  models at minimal overhead.
\newblock In \emph{Proceedings of the IEEE/CVF Conference on Computer Vision
  and Pattern Recognition (CVPR)}, pages 13474--13485, 2026.
\newblock URL
  \url{https://media.eventhosts.cc/Conferences/CVPR2026/CVPR_main_conf_2026_15.pdf}.

\bibitem[Zheng et~al.(2025)Zheng, Liang, Huang, Gao, {Daum\'{e} III}, Kolobov,
  Huang, and Yang]{tracevla}
Ruijie Zheng, Yongyuan Liang, Shuaiyi Huang, Jianfeng Gao, Hal {Daum\'{e} III},
  Andrey Kolobov, Furong Huang, and Jianwei Yang.
\newblock {TraceVLA}: Visual trace prompting enhances spatial-temporal
  awareness for generalist robotic policies.
\newblock In \emph{International Conference on Learning Representations
  (ICLR)}, 2025.
\newblock URL
  \url{https://proceedings.iclr.cc/paper_files/paper/2025/file/8667f264f88c7938a73a53ab01eb1327-Paper-Conference.pdf}.

\bibitem[Lin et~al.(2026)Lin, Ding, Wang, Zhuang, Liu, Tong, Song, Lyu, Huang,
  and Wang]{hifvla}
Minghui Lin, Pengxiang Ding, Shu Wang, Zifeng Zhuang, Yang Liu, Xinyang Tong,
  Wenxuan Song, Shangke Lyu, Siteng Huang, and Donglin Wang.
\newblock {HiF-VLA}: Hindsight, insight and foresight through motion
  representation for vision-language-action models.
\newblock In \emph{Proceedings of the IEEE/CVF Conference on Computer Vision
  and Pattern Recognition (CVPR)}, 2026.
\newblock URL
  \url{https://openaccess.thecvf.com/content/CVPR2026/papers/Lin_HiF-VLA_Hindsight_Insight_and_Foresight_through_Motion_Representation_for_Vision-Language-Action_CVPR_2026_paper.pdf}.

\bibitem[Ye et~al.(2025)Ye, Jang, Jeon, Joo, Yang, Peng, Mandlekar, Tan, Chao,
  Lin, Liden, Lee, Gao, Zettlemoyer, Fox, and Seo]{lapa}
Seonghyeon Ye, Joel Jang, Byeongguk Jeon, Se~June Joo, Jianwei Yang, Baolin
  Peng, Ajay Mandlekar, Reuben Tan, Yu-Wei Chao, Bill~Yuchen Lin, Lars Liden,
  Kimin Lee, Jianfeng Gao, Luke Zettlemoyer, Dieter Fox, and Minjoon Seo.
\newblock Latent action pretraining from videos.
\newblock In \emph{International Conference on Learning Representations
  (ICLR)}, 2025.
\newblock URL
  \url{https://proceedings.iclr.cc/paper_files/paper/2025/hash/45d74e190008c7bff2845ffc8e3facd3-Abstract-Conference.html}.

\bibitem[Bu et~al.(2025)Bu, Yang, Cai, Gao, Ren, Yao, Luo, and Li]{univla}
Qingwen Bu, Yanting Yang, Jisong Cai, Shenyuan Gao, Guanghui Ren, Maoqing Yao,
  Ping Luo, and Hongyang Li.
\newblock Learning to act anywhere with task-centric latent actions.
\newblock In \emph{Proceedings of Robotics: Science and Systems}, 2025.
\newblock URL \url{https://roboticsproceedings.org/rss21/p014.html}.

\bibitem[Yuan et~al.(2026)Yuan, Zhao, Guo, Sui, Yu, Liu, and Wang]{motionvla}
Shanglin Yuan, Weiheng Zhao, Xianda Guo, Wei Sui, Li~Yu, Wenyu Liu, and
  Xinggang Wang.
\newblock {MotionVLA}: Injecting geometric motion into vision-language-action
  model.
\newblock In \emph{Conference on Robot Learning (CoRL)}, 2026.
\newblock URL \url{https://hustvl.github.io/MotionVLA/}.

\bibitem[Yang et~al.(2025)Yang, Wang, Wen, Luo, Zou, Zhang, Wen, and
  Zhang]{efficientvla}
Yantai Yang, Yuhao Wang, Zichen Wen, Zhongwei Luo, Chang Zou, Zhipeng Zhang,
  Chuan Wen, and Linfeng Zhang.
\newblock {EfficientVLA}: Training-free acceleration and compression for
  vision-language-action models.
\newblock In \emph{Advances in Neural Information Processing Systems},
  volume~38, 2025.
\newblock URL
  \url{https://proceedings.neurips.cc/paper_files/paper/2025/hash/3a2ef31a1e45908901adc0ca853a8faf-Abstract-Conference.html}.

\bibitem[Li et~al.(2025)Li, Zhang, Shao, He, and Nie]{cogvla}
Wei Li, Renshan Zhang, Rui Shao, Jie He, and Liqiang Nie.
\newblock {CogVLA}: Cognition-aligned vision-language-action models via
  instruction-driven routing \& sparsification.
\newblock In \emph{Advances in Neural Information Processing Systems},
  volume~38, 2025.
\newblock URL
  \url{https://proceedings.neurips.cc/paper_files/paper/2025/hash/c9028f7874df04843e7bf435ee4cd3c3-Abstract-Conference.html}.

\bibitem[Yin et~al.(2026)Yin, Xu, Yang, Tam, Liu, Yao, Zeng, Cui, Wang, Yin,
  and Lin]{simplememvla}
Cheng Yin, Wang Xu, Junpeng Yang, Sikyuen Tam, Hanyu Liu, Yuan Yao, Xiangrui
  Zeng, Junbo Cui, Yequan Wang, Zhouping Yin, and Yankai Lin.
\newblock {SimpleMemVLA}: A simple but effective native-video memory for
  vision-language-action models.
\newblock \emph{arXiv preprint arXiv:2609.05533}, 2026.

\bibitem[Blattmann et~al.(2023)Blattmann, Dockhorn, Kulal, Mendelevitch,
  Kilian, Lorenz, Levi, English, Voleti, Letts, Jampani, and Rombach]{svd}
Andreas Blattmann, Tim Dockhorn, Sumith Kulal, Daniel Mendelevitch, Maciej
  Kilian, Dominik Lorenz, Yam Levi, Zion English, Vikram Voleti, Adam Letts,
  Varun Jampani, and Robin Rombach.
\newblock Stable video diffusion: Scaling latent video diffusion models to
  large datasets.
\newblock \emph{arXiv preprint arXiv:2311.15127}, 2023.
\newblock URL \url{https://arxiv.org/abs/2311.15127}.

\bibitem[Cherepanov et~al.(2026{\natexlab{b}})Cherepanov, Kachaev, Panov, and
  Kovalev]{mikasavla}
Egor Cherepanov, Nikita Kachaev, Aleksandr~I. Panov, and Alexey~K. Kovalev.
\newblock {MIKASA-Robo-VLA}: Benchmarking memory in {VLA} models for
  long-horizon manipulation.
\newblock \emph{arXiv preprint arXiv:2610.00604}, 2026{\natexlab{b}}.
\newblock URL \url{https://arxiv.org/abs/2610.00604}.

\bibitem[{MIKASA-Robo-VLA contributors}(2026)]{mikasaprotocol}
{MIKASA-Robo-VLA contributors}.
\newblock {MIKASA-Robo-VLA} benchmarking protocol, 2026.
\newblock URL \url{https://mikasarobo.github.io/benchmarking.html}.
\newblock Accessed November 11, 2026.

\bibitem[Chi et~al.(2023)Chi, Feng, Du, Xu, Cousineau, Burchfiel, and
  Song]{diffusionpolicy}
Cheng Chi, Siyuan Feng, Yilun Du, Zhenjia Xu, Eric Cousineau, Benjamin
  Burchfiel, and Shuran Song.
\newblock Diffusion policy: Visuomotor policy learning via action diffusion.
\newblock In \emph{Proceedings of Robotics: Science and Systems}, 2023.
\newblock \doi{10.15607/RSS.2023.XIX.026}.
\newblock URL \url{https://roboticsproceedings.org/rss19/p026.html}.

\end{thebibliography}
}

\clearpage
\appendix
\setcounter{figure}{0}
\setcounter{table}{0}
\renewcommand{\thefigure}{S\arabic{figure}}
\renewcommand{\thetable}{S\arabic{table}}
\renewcommand{\theHfigure}{supp.\arabic{figure}}
\renewcommand{\theHtable}{supp.\arabic{table}}

\newcommand{\suppRoboResults}{%
\begingroup\papertablestyle
\renewcommand{\arraystretch}{0.92}
\setlength{\tabcolsep}{13pt}
\begin{tabular}{@{}lcccc@{}}
\toprule
\textbf{Task} & \textbf{Seed 42} & \textbf{Seed 43} & \textbf{Seed 44} & \textbf{Mean (\%)}\\
\midrule
\multicolumn{5}{@{}l}{\textit{Counting}}\\
BinFill & 33 & 35 & 32 & 66.67\\
PickXtimes & 49 & 48 & 49 & 97.33\\
SwingXtimes & 50 & 50 & 50 & 100.00\\
StopCube & 28 & 28 & 26 & 54.67\\
\addlinespace[2pt]
\multicolumn{5}{@{}l}{\textit{Permanence}}\\
VideoUnmask & 44 & 44 & 45 & 88.67\\
ButtonUnmask & 45 & 45 & 46 & 90.67\\
VideoUnmaskSwap & 16 & 17 & 17 & 33.33\\
ButtonUnmaskSwap & 16 & 18 & 19 & 35.33\\
\addlinespace[2pt]
\multicolumn{5}{@{}l}{\textit{Reference}}\\
PickHighlight & 32 & 31 & 31 & 62.67\\
VideoRepick & 13 & 11 & 12 & 24.00\\
VideoPlaceButton & 42 & 39 & 39 & 80.00\\
VideoPlaceOrder & 22 & 21 & 21 & 42.67\\
\addlinespace[2pt]
\multicolumn{5}{@{}l}{\textit{Imitation}}\\
MoveCube & 44 & 44 & 44 & 88.00\\
InsertPeg & 12 & 13 & 13 & 25.33\\
PatternLock & 12 & 12 & 12 & 24.00\\
RouteStick & 34 & 32 & 32 & 65.33\\
\midrule
\textbf{All tasks} & 492 & 488 & 488 & \textbf{61.17}\\
\bottomrule
\end{tabular}
\endgroup%
}

\newcommand{\suppMikasaResults}{%
\begingroup\papertablestyle
\renewcommand{\arraystretch}{0.91}
\setlength{\tabcolsep}{7pt}
\begin{tabularx}{0.92\textwidth}{@{}Xc*{3}{>{\centering\arraybackslash}p{0.12\textwidth}}@{}}
\toprule
\textbf{Task} & \textbf{Type} & \textbf{Current-only} & \textbf{Keyframes} & \textbf{WeaveMem}\\
\midrule
\multicolumn{5}{@{}l}{\textbf{Short}}\\
GatherAndRecall1 & Cue & 15.00 & 30.00 & 30.00\\
TakeItBack & ST & 30.00 & 30.00 & 30.00\\
RememberShape5 & Cue & 30.00 & 20.00 & 70.00\\
RememberShape9 & Cue & 10.00 & 10.00 & 5.00\\
BlinkCountButtonPressEasy & ST & 25.00 & 40.00 & 95.00\\
BlinkCountButtonPressMedium & ST & 25.00 & 35.00 & 85.00\\
ShellGameShuffleTouch & ST & 25.00 & 5.00 & 35.00\\
ShellGameShuffleColorLampTouch & ST & 25.00 & 25.00 & 40.00\\
InterceptSlow & ST & 25.00 & 30.00 & 15.00\\
InterceptGrabSlow & ST & 30.00 & 15.00 & 15.00\\
\textit{Group mean} &  & 24.00 & 24.00 & 42.00\\
\addlinespace[3pt]
\multicolumn{5}{@{}l}{\textbf{Medium}}\\
TraceShapeEasy & ST & 5.00 & 40.00 & 35.00\\
TraceShapeMedium & ST & 0.00 & 30.00 & 30.00\\
TraceShapeHard & ST & 10.00 & 25.00 & 40.00\\
GatherAndRecall3 & Cue & 10.00 & 15.00 & 15.00\\
GatherAndRecall5 & Cue & 5.00 & 5.00 & 10.00\\
ShellGameShuffleTouch-Long & ST & 25.00 & 15.00 & 30.00\\
ShellGameShuffleColorLampTouch-Long & ST & 35.00 & 15.00 & 15.00\\
BlinkCountButtonPressHard & ST & 15.00 & 15.00 & 95.00\\
RememberColor5-Long & Cue & 15.00 & 20.00 & 40.00\\
RememberShape5-Long & Cue & 10.00 & 15.00 & 60.00\\
\textit{Group mean} &  & 13.00 & 19.50 & 37.00\\
\addlinespace[3pt]
\multicolumn{5}{@{}l}{\textbf{Long}}\\
TraceShapeSeqEasy & ST & 0.00 & 0.00 & 0.00\\
TraceShapeSeqMedium & ST & 0.00 & 0.00 & 0.00\\
TraceShapeSeqHard & ST & 0.00 & 0.00 & 0.00\\
GatherAndRecall7 & Cue & 0.00 & 0.00 & 0.00\\
GatherAndRecall9 & Cue & 0.00 & 0.00 & 0.00\\
BlinkCountButtonPressEasy-Long & ST & 10.00 & 10.00 & 65.00\\
BlinkCountButtonPressMedium-Long & ST & 0.00 & 0.00 & 35.00\\
BlinkCountButtonPressHard-Long & ST & 0.00 & 5.00 & 30.00\\
BunchOfColors3-Long & Cue & 0.00 & 0.00 & 0.00\\
ChainOfColors3-Long & ST & 0.00 & 0.00 & 0.00\\
\textit{Group mean} &  & 1.00 & 1.50 & 13.00\\
\midrule
\textbf{Overall} & & 12.67 & 15.00 & \textbf{30.67}\\
\bottomrule
\end{tabularx}
\endgroup%
}

\section{Additional Real-Robot Rollouts}
\label{sec:supp_real_robot}

Section~\ref{sec:exp_real_robot} and Fig.~\ref{fig:real_robot_setup} report quantitative success on Dual YAM over 30 trials per policy and task. Here we present frame-by-frame demonstration and policy rollouts for both tasks.

\begin{figure}[H]
  \centering
  \includegraphics[width=\textwidth]{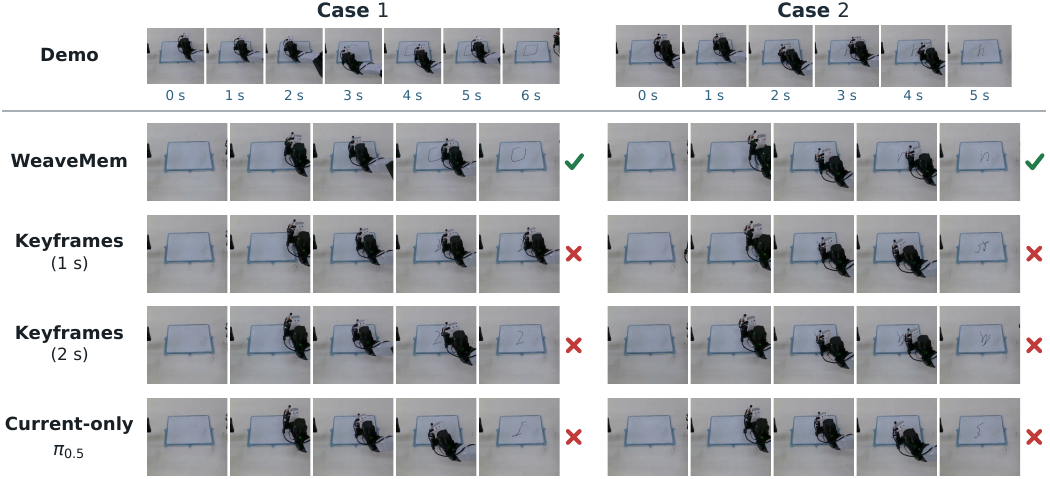}
  \caption{\captitle{Whiteboard writing on Dual YAM.} WeaveMem succeeds in both cases; both keyframe baselines and current-only $\pi_{0.5}$ fail.}
  \label{fig:supp_robot_writing}
\end{figure}

\leadpara{Whiteboard writing.} In Fig.~\ref{fig:supp_robot_writing}, WeaveMem follows the broad outline back toward its starting point in Case~1, leaving a small gap at the top. The two-second keyframe policy draws a narrow, open stroke. In Case~2, WeaveMem reproduces the arch and downward return in the demonstration. The two-second policy adds several turns absent from the demonstrated trajectory.

\begin{figure}[H]
  \centering
  \includegraphics[width=\textwidth]{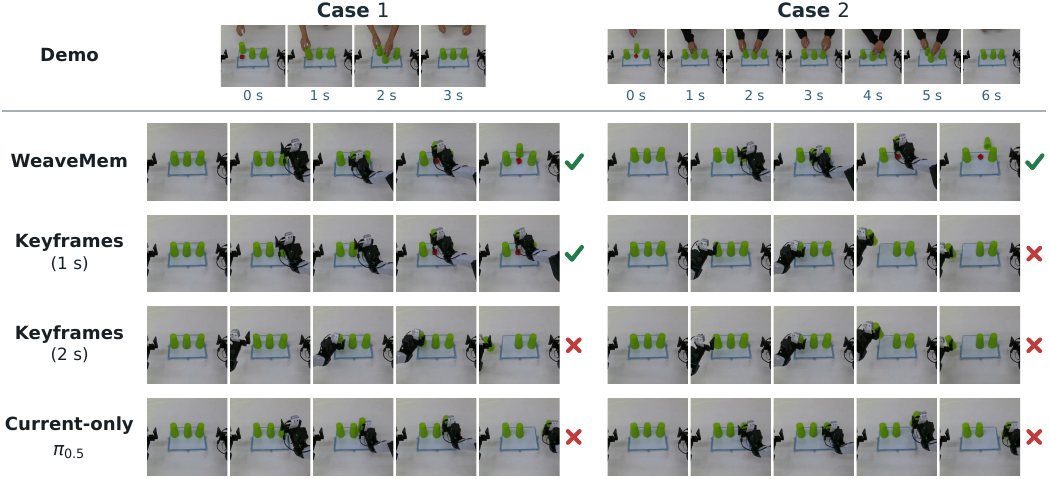}
  \caption{\captitle{Cup swapping on Dual YAM.} WeaveMem finds the block in both cases. The one-second keyframe policy succeeds only in Case~1. The two-second keyframe and current-only policies fail in both.}
  \label{fig:supp_robot_cup}
\end{figure}

\leadpara{Cup swapping.} In Fig.~\ref{fig:supp_robot_cup}, the red block starts on the left in Case~1. After a single swap, WeaveMem and the one-second keyframe policy uncover it under the center cup, while the two-second policy lifts the left cup. In Case~2, the demonstrator swaps the cups three times before leaving them in a row. Both keyframe policies lift the left cup. WeaveMem lifts the center cup and reveals the block.

\vspace{-10pt}
\vspace{-\intextsep}

\clearpage
\section{Demonstration Speed and Training Scale}
\label{sec:supp_scaling_density}

\subsection{Demonstration Speed Robustness}
\label{sec:supp_demo_speed}

\leadpara{Protocol.}
We train each policy independently for 10K updates on 300 trajectories per task from the generated $3\times$ subset, sampling RouteStick and PatternLock equally. For demonstration-conditioned policies, we draw playback speed uniformly from $1\times$, $2\times$, and $3\times$, preserving the first and last demonstration frames. Execution video, states, and action targets retain their original timing. At evaluation, only demonstration speed varies. Each setting includes 50 rollouts per task.

\begin{table}[htbp]
  \centering
  \narrowcap
  \caption{\captitle{Success under demonstration speed changes.} Success (\%) over 100 RoboMME rollouts on RouteStick and PatternLock per setting.}
  \label{tab:supp_demo_speed}
  \begingroup\papertablestyle
  \setlength{\tabcolsep}{14pt}
  \begin{tabular}{@{}lccc@{}}
  \toprule
  \textbf{Policy} & \textbf{$1\times$} & \textbf{$2\times$} & \textbf{$3\times$}\\
  \midrule
  Current-only $\pi_{0.5}$ & 6.00 & 6.00 & 6.00\\
  Keyframes (20 frames) & 68.00 & 55.00 & 45.00\\
  Keyframes (40 frames) & 32.00 & 20.00 & 13.00\\
  \textbf{Ours} & 68.00 & \textbf{71.00} & \textbf{71.00}\\
  \bottomrule
  \end{tabular}
  \endgroup
\end{table}

\leadpara{Effect of playback speed.}
For a keyframe policy, the sampling interval determines both what the policy can see and how much history it must read. When a demonstration plays faster, more of the original motion falls between successive snapshots: a turn in RouteStick or a contact in PatternLock can occur entirely between two keyframes. Denser sampling helps at every tested speed (Table~\ref{tab:supp_demo_speed}), but doubling the number of snapshots also doubles the visual tokens for a given playback length. Even the denser 20-frame policy drops from 68.00\% success at normal speed to 55.00\% at $2\times$ and 45.00\% at $3\times$.

WeaveMem keeps its anchors 40 frames apart and encodes the observed changes between them with DynEx. The policy can thus use evidence about the intervening motion even when a keyframe misses a turn or contact. With the same weights and anchor interval across playback speeds, WeaveMem matches the 20-frame policy at $1\times$ (68.00\%) and reaches 71.00\% at both $2\times$ and $3\times$. At $3\times$, this is a 26-point gain with about 104 history tokens per 40 resampled frames versus 128 for the denser baseline (18.75\% fewer). Across these speeds, encoding interval dynamics preserves enough evidence for action without tuning the keyframe interval to the pace of the demonstration.

\subsection{Task-Level Benefits of Interval Dynamics}
\label{sec:supp_task_scaling}

\begin{figure}[htbp]
  \centering
  \includegraphics[width=0.96\textwidth]{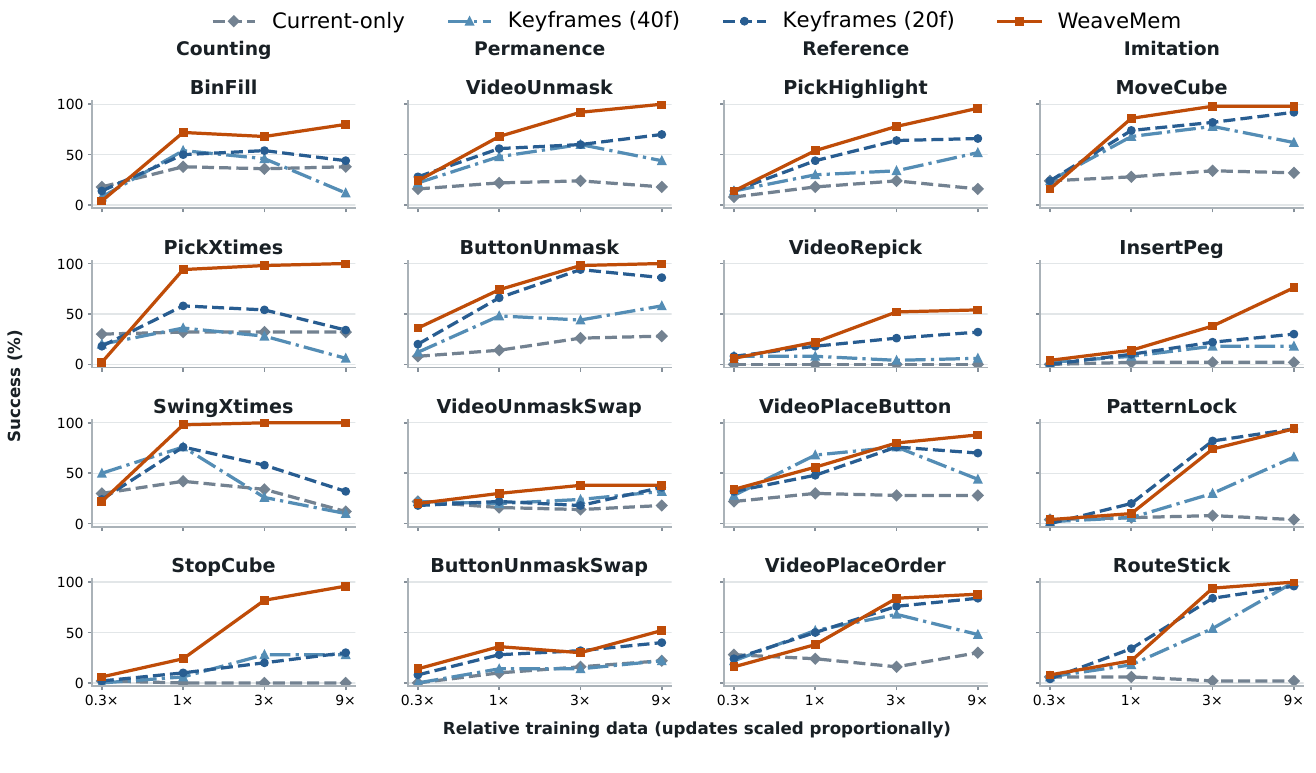}
  \caption{\captitle{Task-level scaling on RoboMME.} Each point reports success over 50 episodes at the final update budget in Table~\ref{tab:scaling}. Keyframe intervals are given in frames. WeaveMem pairs 40-frame anchors with dynamics.}
  \label{fig:supp_scaling_tasks}
\end{figure}

Figure~\ref{fig:supp_scaling_tasks} reports 50 episodes per policy and scale on each of the 16 RoboMME tasks. The 40-frame baseline matches WeaveMem's anchor interval. The 20-frame baseline retains twice as many snapshots over the same interval.

The nested training sets contain 480, 1,600, 4,800, and 14,400 trajectories, with 3K, 10K, 30K, and 90K updates, respectively. At each scale, policies share the data, initialization, and update budget. WeaveMem and the 40-frame keyframe policy use the same anchors. WeaveMem also encodes what happens between them.

At $9\times$, StopCube requires pressing a button on a specified pass of the cube. WeaveMem succeeds in 96.00\% of episodes versus 30.00\% with 20-frame keyframes. VideoRepick tests whether the policy can track a previously picked cube as objects change positions. Success rises from 32.00\% with 20-frame keyframes to 54.00\% with WeaveMem. On InsertPeg, reproducing the demonstrated insertion direction gives a similar contrast (30.00\% versus 76.00\%). Both policies reach 94.00\% on PatternLock; on RouteStick, WeaveMem reaches 100.00\% versus 96.00\% for 20-frame keyframes.

Training scale also affects which policy performs better. On VideoPlaceButton and VideoPlaceOrder, the 40-frame keyframe policy leads WeaveMem at $1\times$. At $9\times$, WeaveMem reaches 88.00\% on both tasks. The 20-frame keyframe policy reaches 70.00\% on VideoPlaceButton and 84.00\% on VideoPlaceOrder. Denser snapshots thus capture much of the evidence for placement order, while the larger gains on StopCube and InsertPeg are consistent with the need to resolve timing and direction between anchors.

\section{History Selection and Inference Efficiency}
\label{sec:supp_efficiency}

We first test whether context helps select useful blocks at a fixed readout budget, then measure how the latency savings change as history grows. Finally, we include online dynamics encoding and action execution to quantify the cost of memory over a full control cycle.

\subsection{History Selection at Fixed Budgets}
\label{sec:supp_selector}
All selection rules use the $9\times$/90K checkpoint and the same 800 episodes at inference seed 42. DynSelect uses the first four layers and samples 32 queries per current view. We set the query-group weights $w_g$ in Eq.~\eqref{eq:blockscore} to 0.90 for vision, 0.05 for instruction, and 0.05 for state. Both current-view encoding and action prediction read the selected history KV. The full causal prefix remains cached.

\begin{table}[htbp]
  \centering
  \narrowcap
  \caption{\captitle{Fixed-budget history selection on RoboMME.} Success (\%) over 200 episodes per category and setting. Bold marks the best rule within each budget and category.}
  \label{tab:supp_full800_selection}
  \begingroup\papertablestyle
  \setlength{\tabcolsep}{12pt}
  \begin{tabular}{@{}clcccc@{}}
  \toprule
  \textbf{$k$} & \textbf{Rule} & \textbf{Count.} & \textbf{Perm.} & \textbf{Ref.} & \textbf{Imit.}\\
  \midrule
  \multirow{3}{*}{2} & Random & 45.00 & 36.00 & 13.00 & 18.00\\
   & Uniform & 46.00 & 22.50 & 9.50 & \textbf{26.00}\\
   & DynSelect & \textbf{75.50} & \textbf{50.00} & \textbf{23.00} & 8.00\\
  \midrule
  \multirow{3}{*}{5} & Random & 77.00 & 64.00 & 24.00 & 51.00\\
   & Uniform & 69.00 & 53.00 & 19.50 & 57.50\\
   & DynSelect & \textbf{94.00} & \textbf{70.00} & \textbf{56.50} & \textbf{61.50}\\
  \midrule
  \multirow{3}{*}{10} & Random & 90.00 & 71.50 & 61.50 & 88.50\\
   & Uniform & 88.50 & \textbf{72.00} & 46.50 & 81.00\\
   & DynSelect & \textbf{94.50} & 71.00 & \textbf{68.50} & \textbf{90.50}\\
  \midrule
  \multicolumn{2}{@{}l}{Full history} & 94.00 & 72.50 & 81.50 & 92.00\\
  \bottomrule
  \end{tabular}
  \endgroup
\end{table}

Random selection samples blocks without replacement. Uniform selection takes blocks at equal intervals along the history. For a given candidate list, all three rules read the same number of whole blocks in chronological order, up to $k$. Their token counts can differ when the selected intervals have different lengths.

With five blocks, DynSelect outperforms both random and uniform selection in all four categories (Table~\ref{tab:supp_full800_selection}). The clearest difference is on Reference: with the same five slots, success reaches 56.50\% under DynSelect, versus 24.00\% with random selection and 19.50\% with uniform spacing. Conditioning the choice on the current decision thus helps recover useful evidence at the same block budget. The benefit varies with the task and budget: with only two blocks, DynSelect leads in three categories, whereas uniform coverage works better for Imitation (26.00\% versus 8.00\%).

\subsection{Policy Latency at Different History Lengths}
{\looseness=-1 Table~\ref{tab:supp_history_length} extends the fixed-budget comparison in Fig.~\ref{fig:speed} by varying the available history length. We report median and 95th-percentile latency for 32 single-request H100 passes at each length. All three settings use pre-encoded visual and history features (excluding image encoder overhead) to isolate policy readout cost. Timing includes prefix processing, block scoring when used, and action generation; the 80\,s point matches a longer history's token count.\par}

\begin{table}[htbp]
  \centering
  \narrowcap
  \caption{\captitle{History-length sweep on H100.} Entries report P50 / P95 (ms); the 80\,s point matches token count.}
  \label{tab:supp_history_length}
  \begingroup\papertablestyle
  \setlength{\tabcolsep}{14pt}
  \begin{tabular}{@{}cccc@{}}
  \toprule
  \textbf{History} & \textbf{Recompute} & \textbf{Reuse KV} & \textbf{DynSelect ($k=10$)}\\
  \midrule
  10\,s & 63.10 / 63.93 & 58.50 / 59.44 & 54.67 / 55.23\\
  20\,s & 74.48 / 75.08 & 66.89 / 67.53 & 62.97 / 63.55\\
  40\,s & 102.33 / 103.12 & 82.76 / 83.59 & 73.75 / 74.60\\
  80\,s & 172.68 / 173.86 & 123.68 / 124.69 & 76.88 / 77.58\\
  \bottomrule
  \end{tabular}
  \endgroup
\end{table}

At 10 and 20\,s, all five and ten available blocks fit within the budget; DynSelect skips scoring and reads every block, running 3.83 and 3.92\,ms faster than full-history KV reuse at the median. Beyond 20\,s, the scaling curves diverge sharply: from 10 to 80\,s, full recomputation rises by 109.58\,ms (63.10 to 172.68\,ms) and full KV reuse rises by 65.18\,ms (58.50 to 123.68\,ms), as every denoising step attends over the entire cached prefix. Under DynSelect ($k=10$), doubling history from 40 to 80\,s adds only 3.13\,ms (73.75 to 76.88\,ms), saving 46.80\,ms over full KV reuse because only four-layer scoring scales with candidate count while deeper vision and action layers read at most ten blocks. Across all four lengths, the P95--P50 spread remains within 0.85\,ms.

\subsection{End-to-End Control-Cycle Latency}
\label{sec:supp_control_cycle}
We time the RoboMME control cycle on one H100 over trajectories with 0--60\,s of history. Each cycle spans executing ten actions at 20\,Hz and waiting for the next action chunk. Table~\ref{tab:supp_control_cycle} compares current-only $\pi_{0.5}$ with two WeaveMem schedules using DynSelect ($k=10$), encoding observations during or after execution.

\begin{table}[htbp]
  \centering
  \narrowcap
  \caption{\captitle{Mean end-to-end control-cycle latency on RoboMME (ms).}}
  \label{tab:supp_control_cycle}
  \begingroup\papertablestyle
  \setlength{\tabcolsep}{12pt}
  \begin{tabular}{@{}lccc@{}}
  \toprule
  \textbf{Policy} & \textbf{Execution} & \textbf{Decision wait} & \textbf{Full cycle}\\
  \midrule
  Current-only $\pi_{0.5}$ & 500.07 & 90.84 & 590.91\\
  \textbf{WeaveMem} & 500.07 & 113.55 & 613.62\\
  WeaveMem (serial DynEx) & 500.07 & 179.19 & 679.26\\
  \bottomrule
  \end{tabular}
  \endgroup
\end{table}

WeaveMem completes a control cycle in 613.62\,ms on average, only 22.71\,ms (3.8\%) longer than current-only $\pi_{0.5}$ (Table~\ref{tab:supp_control_cycle}). Running DynEx serially after chunk completion adds 88.35\,ms to decision wait (179.19 versus 90.84\,ms), stalling execution while newly observed frames are compressed. Overlapping DynEx with the 500.07\,ms movement window absorbs 65.64\,ms (74.3\%) of this memory overhead during physical motion, leaving only tail observations near the chunk boundary and selective KV readout on the critical path. Effective control throughput thus stays within 4\% of the memory-free baseline (1.63 versus 1.69 chunks/s) over histories up to 60\,s.

\subsection{History Order and KV Reuse}
\label{sec:supp_history_order}
Interleaving anchors and dynamics improves 40K success from 59.13\% to 61.17\% on RoboMME (Table~\ref{tab:supp_history_order}). With all anchors grouped first, each new anchor invalidates the growing suffix of cached dynamics. Interleaving appends the anchor after that suffix and preserves its KV entries.

\begin{table}[htbp]
  \centering
  \narrowcap
  \caption{\captitle{History order and cache reuse.} Old positions recomputed when an anchor enters a 60\,s history.}
  \label{tab:supp_history_order}
  \begingroup\papertablestyle
  \setlength{\tabcolsep}{14pt}
  \begin{tabular}{@{}lcc@{}}
  \toprule
  \textbf{Layout} & \textbf{Success (\%)} & \textbf{Old positions recomputed}\\
  \midrule
  Grouped & 59.13 & 1,200\\
  Interleaved & \textbf{61.17} & \textbf{0}\\
  \bottomrule
  \end{tabular}\endgroup
\end{table}

At 20\,Hz, a 60\,s execution history accumulates 1,200 transition dynamics tokens. Under causal attention, inserting a new anchor ahead of a grouped dynamics block shifts the prefix seen by all 1,200 cached tokens and forces full KV recomputation at every anchor boundary, whereas chronological interleaving strictly appends new tokens with zero suffix invalidation. Keeping each anchor contiguous with its following interval dynamics also raises closed-loop success by 2.04 percentage points, as causal layers bind local state--change pairs directly in temporal order.

\section{Dynamics Reconstruction}
\label{sec:supp_reconstruction}

\begin{figure}[htbp]
  \centering
  \includegraphics[width=0.98\textwidth]{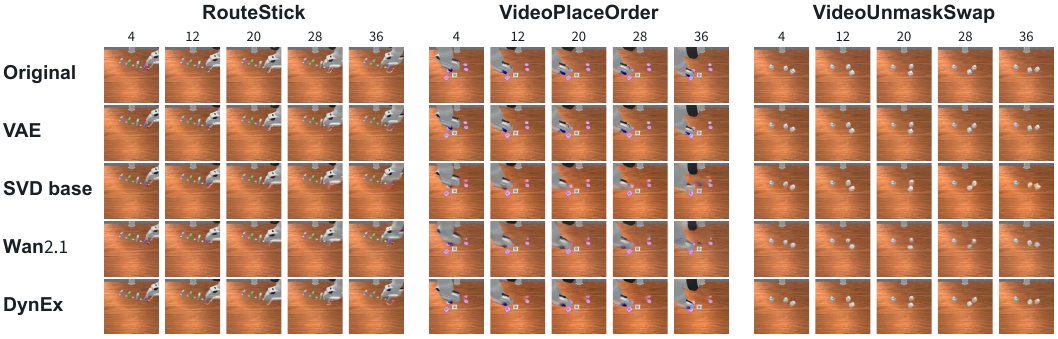}
  \caption{\captitle{Interval reconstruction on RoboMME.} Each task uses a shared anchor and target frames across the original video, SVD VAE reconstruction, SVD base, Wan2.1, and DynEx. Numbers are frame offsets from the anchor.}
  \label{fig:supp_reconstruction_backbones}
\end{figure}

\noindent\begin{minipage}[t]{0.51\textwidth}
\vspace{0pt}%
\noindent\textbf{MIKASA reconstructions.}
Figure~\ref{fig:supp_mikasa_reconstruction} compares DynEx with the VAE reference on MIKASA. In the shell game, the three cups form an upward diagonal in the first column and a downward diagonal in the last. Those endpoints alone miss the return to the initial layout in the third column. DynEx reproduces the alternating layouts in all four columns while the gripper above stays nearly still. In InterceptMedium, the small object moves in from the left toward the gripper. In TraceShapeEasy, the green marker provides a fixed reference. The tool tip approaches it in the second column and lies to its right by the fourth. The marker's edges soften in the reconstruction, but its position relative to the tip remains clear.

\medskip
\noindent\textbf{RoboMME reconstructions.}
In Fig.~\ref{fig:supp_reconstruction_backbones}, each column compares the same instant across reconstructions. The VAE row decodes the target latents directly and serves as the reference. In VideoUnmaskSwap, the two cups on the right are nearly vertically aligned at frame 20 and side by side at frame 36. Both arrangements are visible in DynEx. SVD base also captures the displacement, though the cup outlines are blurred at frame 36. In VideoPlaceOrder, the blue object remains visible near the DynEx gripper as it approaches the lower target. In RouteStick, the gripper displacement is easier to follow than the thin stick tip. These clips illustrate which changes survive compression and where fine spatial detail is harder to recover.
\end{minipage}\hfill
\begin{minipage}[t]{0.46\textwidth}
\vspace{0pt}%
\centering
\captionsetup{hypcap=false,skip=4pt}
\includegraphics[width=\linewidth]{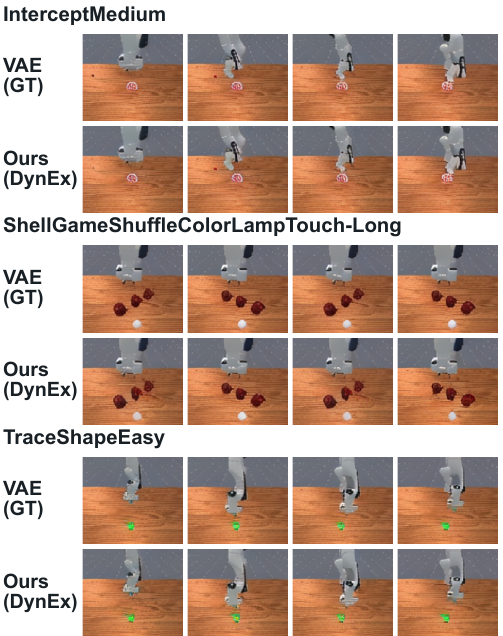}
\captionof{figure}{\captitle{Interval reconstruction on MIKASA.} VAE (GT) decodes the target VAE latents. Ours (DynEx) reconstructs from interval tokens with the same anchor and VAE decoder.}
\label{fig:supp_mikasa_reconstruction}
\end{minipage}\par\medskip

\leadpara{Reconstruction metrics.}
A blurred stick tip in RouteStick affects few pixels in a full-frame average dominated by the static tabletop. Changed-region scores give its moving boundary more weight. We identify these regions by thresholding the maximum absolute RGB difference between adjacent reference frames at 8 on the 0--255 scale and dilating the mask with a $3\times3$ kernel. We exclude anchors and measure feature errors in each encoder's own space.

\section{Implementation Details}
\label{sec:supp_implementation}

\leadpara{Real-robot policy training.}
We collected 100 demonstration--execution recordings per task at 30\,Hz on Dual YAM. For each method, we fine-tune a single $\pi_{0.5}$ policy jointly on writing and cup swapping. The policy takes an instruction, three camera views, and a 14-dimensional robot state, and predicts 50 joint and gripper commands. Our policy augments two-second visual anchors with dynamics from an SVD extractor pretrained on a mixture of RoboMME and real-robot videos.

\leadpara{Policy training in simulation.}
We fine-tune $\pi_{0.5}$ on 1,600 RoboMME trajectories (16 tasks) and 7,500 MIKASA trajectories (30 tasks). Both policies use 40-frame anchors and a 2,048-dimensional dynamics feature per observed transition. Standard RoboMME ablations use 20K updates.

\leadpara{DynEx pretraining.}
We sample clips of 64 consecutive frames from each benchmark's training videos at 10\,fps and center-crop them to $256\times256$ for RoboMME and $128\times128$ for MIKASA. A frozen SVD VAE provides the latents. Both extractors learn from latent reconstruction, temporal differences, and anchor-to-target RAFT-Small flow; RoboMME also supplies tracking masks. The policy uses the frozen 200K extractor on RoboMME and the 100K extractor on MIKASA. Table~\ref{tab:supp_training_hparams} summarizes the optimization settings.

\begin{table}[htbp]
  \centering
  \narrowcap
  \caption{\captitle{Training hyperparameters.} All runs use AdamW with warmup and cosine decay.}
  \label{tab:supp_training_hparams}
  \begingroup\papertablestyle
  \setlength{\tabcolsep}{14pt}
  \begin{tabular}{@{}lccc@{}}
  \toprule
  \textbf{Setting} & \textbf{Dual YAM policy} & \textbf{Simulation policies} & \textbf{DynEx pretraining}\\
  \midrule
  Updates (schedule) & 10K & 40K & 200K\\
  Global batch size & 128 & 128 & 128\\
  Peak learning rate & 2.50e-5 & 2.50e-5 & 1.00e-4\\
  Final learning rate & 2.50e-6 & 2.50e-6 & 1.00e-5\\
  Warmup steps & 1,000 & 1,000 & 500\\
  \bottomrule
  \end{tabular}\endgroup
\end{table}

\section{Full Benchmark Results}
\label{sec:supp_full_results}

\leadpara{RoboMME results across inference seeds.}
The same 40K checkpoint succeeds in 1,468 of 2,400 rollouts across seeds 42--44 (61.17\% overall). The sample standard deviation is 0.29 percentage points (Table~\ref{tab:supp_robomme_seeds}). Within each task, the three seeds differ by at most three successes out of 50. ButtonUnmask succeeds in 45--46 trials per seed, versus 16--19 for ButtonUnmaskSwap.

\begin{table}[!htbp]
  \centering
  \narrowcap
  \caption{\captitle{RoboMME inference-seed breakdown.} Counts are out of 50 per task and 800 overall. The mean is the success rate across seeds.}
  \label{tab:supp_robomme_seeds}
  \suppRoboResults
\end{table}

\leadpara{MIKASA results by horizon.}
Table~\ref{tab:supp_mikasa_tasks} gives equal weight to the short, medium, and long horizons (ten tasks each). All policies use 250 training trajectories and 20 evaluation episodes per task. WeaveMem exceeds keyframes by 18.00 points on short tasks and 17.50 on medium tasks.

\leadpara{MIKASA memory categories.}
Cue memory covers object, capacity, and prospective tasks, such as recalling a previously shown shape. Spatiotemporal memory covers spatial, tracking, temporal, sequential, and procedural tasks. On the long-horizon tasks, WeaveMem scores 65.00\%, 35.00\%, and 30.00\% on the Easy, Medium, and Hard blink-counting variants. WeaveMem thus improves on keyframes at all three difficulty levels when the task requires recalling how many times a light flashed.

\begin{table}[H]
  \centering
  \medcap
  \caption{\captitle{MIKASA-Robo-VLA-30 per-task results.} Success (\%) over 20 episodes per task. All policies use final 40K checkpoints. ST denotes spatiotemporal memory.}
  \label{tab:supp_mikasa_tasks}
  \suppMikasaResults
\end{table}

\section{Limitations and Future Work}
\label{sec:supp_limitations}

Tasks in the same environment can share a DynEx extractor. Moving to a new robot platform or environment, however, typically requires collecting target-domain video and training or adapting the extractor, which adds to the cost of deployment. A dynamics extractor that generalizes across platforms, viewpoints, and tasks could reduce this dependence on target-domain data.

We aim to train a larger, general-purpose memory VLA on large-scale human egocentric video and robot interaction trajectories. Human video illustrates which states and changes to retain over long interactions. Robot trajectories supervise when to use this history, so one policy can act on demonstrations and past observations in new tasks.

\end{document}